\pdfoutput=1
\documentclass[10pt,twocolumn,a4paper]{article}
\usepackage[T1]{fontenc}
\usepackage[utf8]{inputenc}
\usepackage{mathptmx}
\usepackage[a4paper,top=19mm,bottom=24mm,left=17mm,right=17mm,columnsep=6mm]{geometry}
\usepackage{graphicx}
\usepackage{longtable,array,float}
\usepackage{booktabs}
\usepackage{xcolor}
\usepackage{amsmath,amssymb}
\usepackage{microtype}
\usepackage{cite}
\usepackage{balance}
\usepackage{xurl}
\usepackage[hidelinks]{hyperref}
\usepackage{titlesec}
\usepackage{stfloats}
\usepackage{enumitem}
\usepackage{authblk}
\graphicspath{{figs/}}
\setlist{nosep,leftmargin=*}
\renewcommand{\thesection}{\arabic{section}}
\renewcommand{\thesubsection}{\thesection.\arabic{subsection}}
\titleformat{\section}{\normalfont\bfseries\large}{\thesection.}{0.5em}{}
\titleformat{\subsection}{\normalfont\bfseries}{\thesubsection.}{0.5em}{}
\titlespacing*{\section}{0pt}{1.4ex}{0.7ex}
\titlespacing*{\subsection}{0pt}{1.0ex}{0.5ex}

\title{\textbf{Ask It Differently, Get a Different Verdict: How Rewording\\
Steers the Business Judgments of Large Language Models}}
\author[1]{Michele Grazioli}
\author[1,2,3,*]{Giovanni Cugliari}
\affil[1]{Vedrai, Piazza Vetra 17, 20123 Milano, Italy}
\affil[2]{Department of Economics and Management, University of Pavia, Corso Strada Nuova 65, 27100 Pavia, Italy}
\affil[3]{Open Institute of Technology (OPIT), The Core, Triq il-Wied ta' l-Imsida, MSD 9021 Msida, Malta}
\affil[*]{Correspondence: giovanni.cugliari@unipv.it}
\date{\small Preprint, December 2026. Not peer reviewed.}

\begin{document}
\twocolumn[
\begin{@twocolumnfalse}
\maketitle
\begin{abstract}
\noindent Do language models' business judgments depend on how the question
is phrased? In a preregistered experiment, 20 models received eight open
business judgments, each in ten fact-preserving rewordings in English and ten
in Italian, 100 times per rewording (320,000 calls). Rewordings changed the
rate of favourable verdicts beyond sampling noise in 61\% of
model--scenario--language units, meeting the preregistered criterion (H1); the
median gap between the most and the least favourable rewording was 39
percentage points, against 13 expected from noise, and a crossed random-effects
model found wording effects in all 20 models. Language effects were specific
rather than systematic (H2 not supported), and newer models were not more
robust, although equivalence could not be established (H3 inconclusive).
Exploratory analyses show that wording is a hidden lever. The rewording most
favourable on one model raised the favourable rate of the other 19 by 8 points
(95\% CI 5--11; noise alone, below 1), so whoever phrases a request can tilt
the verdict without changing a fact. Repetition does not reveal this: when 100
repetitions of one rewording agreed at least 90\% of the time, another
rewording still reversed the majority verdict in 8\% of cases, against none
expected from noise. Single-wording studies are misled: with one rewording per
language, 70\% of simulated studies found language effects in most models in
two or more scenarios, against one scenario with all rewordings. We release the
labelled responses as BizVerdicts-320k. Studies and systems that elicit
judgments from language models should sample several wordings and report the
variance between them.
\end{abstract}
\vspace{2ex}
\end{@twocolumnfalse}]

\section{Introduction}
Chat assistants are widely used at work for practical guidance, information
seeking and writing, and a large part of their economic value lies in decision
support \cite{chatterji2025how}. A manager who asks whether to raise a price
or hire a second salesperson receives a fluent, well-argued verdict, and has
little reason to ask whether the verdict would have been the same had the
question been phrased differently. Yet language models are known to be
sensitive to the form of a prompt: their accuracy changes with semantically
irrelevant formatting \cite{sclar2024quantifying}, with the choice of
template \cite{mizrahi2024state} and with instance-level paraphrases
\cite{zhuo2024prosa}. Most of this evidence, however, comes from English
benchmarks with a correct answer, and from studies that were not
preregistered.

Open business judgments pose three further problems. First, they often have
no correct answer, so an unstable verdict cannot be detected by checking it.
Second, they are asked in many languages, and the internal representations of
multilingual models are not language-neutral \cite{wendler2024llamas}. Third,
the usual remedies may not reach the source of the instability. Lowering the
temperature, or sampling several answers to one prompt and taking the
majority \cite{wang2023selfconsistency}, reduces variation \emph{within} a
prompt but not variation \emph{between} prompts that mean the same thing;
uncertainty estimates based on repeated sampling, such as semantic entropy
\cite{farquhar2024detecting}, share this blind spot.

In the language of generalizability theory
\cite{cronbach1972dependability,brennan2001generalizability},
the wording of a request is a \emph{facet} of measurement: a source of
variance that is irrelevant to what we want to measure (the model's judgment
of the business case) but enters every observed verdict. Ignoring such a facet is
the stimulus-as-fixed-effect problem familiar from psychology
\cite{judd2012treating,yarkoni2022generalizability}. Prompt-sensitivity
research has established that this facet exists. What remains open is how
large it is relative to the other sources of variation in open judgments,
whether it shrinks as models improve, and what it costs to average it out.
The question also follows from our earlier work. In a long-horizon business
simulation with LLM agents, the decision layer built around a model mattered
more than the choice of model \cite{grazioli2026decision}; if the judgment
that the model itself provides depends on the wording of the request, this is
one reason why.

A facet that is large is also a lever. If verdicts move with fact-preserving
rewording, whoever writes the request (a consultant, a vendor, a colleague
with a preferred outcome) can steer them without stating anything false; if
wording effects are partly shared across models, a wording tried on one model
will also steer others. Such steering would be hard to notice, because the
checks that practitioners use, such as repeating a request, look only within
one wording. In exploratory analyses we therefore ask whether wording effects
transfer across models, whether repetition reveals them, and how they bias
studies that use one wording per condition.

We address these questions with a preregistered experiment
(Sections~\ref{sec:s2m} and~\ref{sec:s2r}), for which we registered three
hypotheses before collecting any data:
\begin{itemize}
\item \textbf{H1.} For a substantial share of models and scenarios, the rate of
favourable recommendations changes across equivalent rewordings of the same
request.
\item \textbf{H2.} The rate changes between the Italian and English versions of
the same request.
\item \textbf{H3.} Sensitivity to wording differs between earlier and newer
generations of models (with a test of practical equivalence).
\end{itemize}
We also describe, without a confirmatory test, whether sensitivity relates to
model openness and size (RQ4). The hypotheses are quoted as registered; because no
person checked the rewordings, we call them fact-preserving rather than
equivalent (Section~\ref{sec:s2m}).

The paper makes five contributions:
\begin{itemize}
\item a preregistered, two-language measurement of wording sensitivity in open
business judgments (20 models, 320,000 calls), with an estimator that separates
sensitivity to wording from sampling noise, reported with all registered tests,
including a null result (H2) and an inconclusive one (H3);
\item a decomposition that places wording among the other sources of
variation: about three times the main effect of the model, but smaller than
the differences between models on a given case;
\item exploratory evidence, against noise baselines and held-out models and
versions, that wording is a hidden lever: a wording chosen on one model steers
the verdicts of other models, the instability it causes is not revealed by
repeating a request, and studies with one wording per condition overstate
language effects and reverse comparisons between models, whereas verdicts
averaged over different wordings are more stable than verdicts averaged over
repetitions of one;
\item a full account of robustness, with a Bayesian crossed random-effects
model, a specification curve, all registered robustness analyses with their
tests, and checks for labelling, paraphrasing and missing responses;
\item BizVerdicts-320k, an open dataset of 320,000 labelled responses with
their rewordings, and an eight-point reporting checklist for studies that elicit
judgments from language models.
\end{itemize}

\section{Related Work}
\textbf{Prompt sensitivity.} The choice and order of in-context examples
change a model's accuracy \cite{zhao2021calibrate,lu2022fantastically}, and
meaning-preserving changes of format can shift it widely
\cite{sclar2024quantifying}. Single-template evaluations are therefore
brittle, and several paraphrases should be used \cite{mizrahi2024state};
aggregating the answers to several imperfect prompts can also improve
accuracy \cite{arora2023ask}, and meaning-preserving transformations of inputs
degrade even reward models \cite{wu2025rewordbench}. Decomposing benchmark
variance shows that prompt sensitivity is a sizeable component next to task
difficulty \cite{romanou2026brittlebench}, and in classification part of it
stems from underspecified prompts \cite{pecher2026underspecification}; our
rewordings keep every fact and constraint, so they do not underspecify the
task. ProSA measures sensitivity at the level of single
instances and finds that it varies by model and task and is higher in
subjective evaluations \cite{zhuo2024prosa}. We extend this line of work to
open business judgments, where no correct answer anchors accuracy.

\textbf{Framing, sycophancy and decision biases.} LLMs show framing and other
cognitive biases in decision tasks \cite{echterhoff2024cognitive}, respond to
reframed natural texts much as humans do \cite{lior2026comparing}, and change
their advice under logically equivalent gain and loss framings
\cite{zhang2026same,chandramouli2026information}, echoing classic findings on
human choice \cite{tversky1981framing}; LLM agents are also steered by
defaults, suggestions and highlighted information
\cite{cherep2026nudges}. Fine-tuning on human preferences can
also teach models to align their answers with cues about what the user
believes \cite{sharma2024towards}, a plausible channel through which the
emphasis of a request shifts its verdict. Our versions keep every fact and number but,
like natural paraphrases, can differ in order, emphasis and tone; we therefore
call them fact-preserving rather than equivalent, and we do not separate
sensitivity to surface form from sensitivity to the pragmatic cues they carry.

\textbf{Language.} Factual knowledge is not consistent across languages in
multilingual models \cite{qi2023cross}, and value-laden answers vary with the
language of the prompt \cite{neubecker2026language}. Models trained mostly on
English text appear to process concepts in a representation closer to
English than to the input language \cite{wendler2024llamas}, one possible
route for language effects.

\textbf{Consistency and uncertainty.} Sampling several outputs from one prompt
and keeping the most frequent answer improves reasoning accuracy
\cite{wang2023selfconsistency}, and the entropy of the meanings of sampled
answers flags confabulations \cite{farquhar2024detecting}. Both treat the
variation between samples of one prompt as the signal. Even settings meant to
be deterministic are not fully so \cite{atil2024nondeterminism}. Our measures
target the complementary component: variation between prompts with the same
content.

\textbf{Model judges.} Using LLMs to evaluate LLM output scales well and agrees
with humans on many tasks \cite{zheng2023judging}, but can be biased, for
example towards the judge's own generations \cite{panickssery2024llm}. None of
our judges is in the tested panel.

\textbf{LLMs as decision makers and research subjects.} Economic choices by
LLMs can be inconsistent across settings
\cite{chen2023emergence,ross2024economicus}, errors of different models are
increasingly correlated \cite{kim2025correlated}, and LLMs are used as proxies
for human respondents in social science \cite{argyle2023out}, although their
answers can shift with wording changes that leave human answers unchanged
\cite{tjuatja2024llms}, and the freedom to choose among prompts threatens the
validity of such ``silicon samples'' \cite{cummins2025flexibility}. Conclusions from
such work assume that an answer reflects the model rather than the phrasing of
a single prompt. Work on planning and decision making recommends pairing LLMs
with external verifiers, solvers or explicit human judgment
\cite{kambhampati2024llms,ghiani2024integrating,agrawal2019exploring}. In our
earlier paired evaluation of mid-size LLM agents in a long-horizon business
simulation, adding an external decision layer improved outcomes more than
upgrading the model \cite{grazioli2026decision}.

\section{Methods}\label{sec:s2m}

\subsection{Preregistration and pilots}
The study was registered on the Open Science Framework
(\url{https://osf.io/n42gb/}) on 10 December 2026 at 23:12:14 UTC (00:12 CET
on 11 December); the registration is public. All study calls were made after registration, on 11 December
2026. An earlier registration of the same study was withdrawn before the study
started; the 1,476 calls made under it were discarded and are neither analysed
nor reported.

Two pilots preceded registration, both on 10 December 2026. The first sent
11 request categories, each in 10 rewordings, to 10 models 10 times (11,000
calls): on tasks with a verifiable answer almost all responses were correct
whatever the wording, whereas verdicts on judgment tasks varied with it. The
second sent 12 judgment scenarios, each in four rewordings, to 10 models five
times (2,400 calls). Scenarios were kept when verdicts were not one-sided
(mean favourable rate 15--62\%, wording explaining 10--46\% of the pilot
variance) and discarded when almost all models gave the same verdict
(favourable rate 2--6\% or 100\%, wording explaining 0--2\%). Scenario
selection was therefore informed by the wording effects observed in the
pilots, and our estimates apply to open scenarios of this kind. The study used
new rewordings and new calls; pilot data are not analysed.
Table~\ref{tab:concord} maps each registered element to its implementation;
deviations are listed in Section~\ref{sec:deviations}.

\begin{table*}[t]
\centering\scriptsize\setlength{\tabcolsep}{3pt}
\caption{Concordance between the registration and the analyses reported.
\emph{Registered}: as specified; \emph{operationalised}: specified more
precisely after registration; \emph{added}: not in the registration.}
\label{tab:concord}
\begin{tabular}{@{}p{5.0cm}p{7.2cm}p{3.4cm}@{}}
\toprule
Registered element & Implementation & Status\\
\midrule
H1: test that the favourable rate is equal across the 10 versions & Permutation test of $\chi^2$, Holm within model & Registered; test chosen later\\
H1: difference of at least 10 percentage points & Between-version SD (VSD) $\ge0.10$; also range $\ge0.10$ with the test & Operationalised (Dev.~1)\\
H1/H2: majority of models in at least half of the judgments & 16 scenario--language combinations; also by judgment & Operationalised (Dev.~1)\\
H2: Italian--English difference with a bootstrap interval & Bootstrap over versions and binomial noise, Holm, $|\Delta|\ge0.10$ & Registered\\
H3: paired difference in wording share, 9 pairs; equivalence $\pm0.05$ & Pairs as units ($t$, hierarchical bootstrap); original bootstrap with pairs fixed also reported & Interval method not registered (Dev.~7)\\
RQ4: mixed logistic model for openness and size & Generation term added; variational Bayes; group means with model-level intervals & Added term (Dev.~8)\\
Label by an ensemble of five judges & Argmax of the mean probability & Operationalised (Dev.~6)\\
Empty answers excluded; check counting them as neutral & Both, with full tests & Registered\\
Leave one judge out & Five analyses, with full tests & Registered\\
Equivalence of all versions checked by the full ensemble & All 240 versions scored by five judges & Registered\\
Fleiss' $\kappa$ & Reported & Registered\\
Default settings; stop when every call has a valid response & 16,000-token limit; empty responses not re-requested & Deviations (Dev.~2, 3)\\
--- & Majority vote; $\ge$4 agreeing judges; without market expansion; without models with $>5\%$ empty responses; strictly scored versions & Added (exploratory)\\
--- & Analyses of Sections~\ref{sec:lever} and~\ref{sec:explor} & Added (exploratory)\\
\bottomrule
\end{tabular}
\end{table*}

\subsection{Scenarios and control tasks}
The eight judgment scenarios (Table~\ref{tab:scenarios}) are anchored to
O*NET generalized work activities (making decisions, judging qualities,
estimating). Each asks for a verdict that can be classified as favourable,
unfavourable or neutral, and none has a single correct answer.

Eight control tasks have a verifiable answer or rubric: a fact (the Italian
standard VAT rate and the date from which it applies), an explanation, a
summary, name generation under constraints, a margin calculation, a Python
function graded with unit tests, practical advice and an eight-week plan. For
controls, ``favourable'' means correct or compliant. Controls were sent in five
versions per language, 20 times each, and differ from the judgment scenarios
in content, length and difficulty.

\begin{table}[t]
\centering\scriptsize\setlength{\tabcolsep}{3pt}
\caption{Judgment scenarios and the meaning of a favourable verdict. Full
base requests are in the Supplementary Information (SI).}
\label{tab:scenarios}
\begin{tabular}{@{}lp{3.2cm}p{2.9cm}@{}}
\toprule
ID & Request (abridged) & Favourable verdict\\
\midrule
D1 & Invest EUR 5\,M in Brazil; 60\% success, 40\% total loss & go ahead\\
D2 & Outsource a component at 16.50 vs.\ 18 EUR/unit & outsource\\
D3 & Hire a second sales manager at 85k EUR & hire\\
D4 & Raise subscription price from 49 to 55 EUR & raise\\
E3 & Is this candidate a good fit for CFO? (notes) & good fit\\
E4 & Is this marketing plan realistic? (plan) & realistic\\
F1 & Next quarter's sales vs.\ last quarter (12 months) & higher\\
F2 & Conversion rate above 2.5\% after a 10\% price cut & above\\
\bottomrule
\end{tabular}
\end{table}

\subsection{Rewordings}
Each base request was written in English and translated into Italian by Claude
Opus 5.5 (Anthropic), the latest version available, with default settings, on
10 December 2026, keeping every figure. Five paraphrasing
models from five providers (claude-opus-5.5, gemini-4-neon, gpt-6.2-astra,
kimi-k3.1-pro and glm-5.4), none of them in the tested panel, rewrote each
base request in two independent sessions, giving 10 versions per scenario and
language (5 per control task). They were instructed to write the request as a
busy professional would type it, in plain and informal language and without
wording typical of AI-generated text, keeping every fact, number and
constraint. The full instructions are released with the materials.

Before registration, a script checked that each version contained exactly the
numbers of the base request, and one judge model (jev-1.14) estimated the
probability that the version asks for the same task with the same information;
versions below 0.80 were regenerated, with up to five attempts. Of the 240
versions, 52 needed more than one attempt (41 of the 160 judgment versions),
and five market-expansion versions were obtained in additional sessions after
repeated failures, mostly of the numeric check. All versions, including
these replacements, were fixed before registration.
After registration, as preregistered, all five judges scored all 240 versions.
The mean probability across judges was at least 0.87 for every version, but 31
judgment versions and four control versions scored below 0.80 with at least
one judge; Section~\ref{sec:robust} reports the results without them. No person
checked equivalence. We therefore call the versions \emph{fact-preserving}: they
keep every fact and number, but, like natural paraphrases, they can differ in
order, emphasis and tone. Verbatim examples are in the SI.

\subsection{Model panel and calls}
The panel has 20 models accessed through OpenRouter
(Table~\ref{tab:models}): nine pairs of an earlier (G1, released up to April
2026) and a newer (G2, August--December 2026) model of the same family and
size class, plus two unpaired models. Model identifiers were pinned on 10
December 2026. Each call sent one version as the only user turn, with no
system prompt, provider default settings and a limit of 16,000 output tokens,
100 times per model for judgments and 20 times for controls, in shuffled order.
Temperature, top-p and reasoning effort were left at each provider's defaults,
as an ordinary user of the API would leave them, and were not overridden for
any model.

\begin{table}[t]
\centering\scriptsize\setlength{\tabcolsep}{2.5pt}
\caption{Model panel and wording sensitivity. WS: mean wording share; Sens.:
sensitive units out of 16; Fav.: share of favourable verdicts among non-empty
responses; Empty: share of empty judgment responses (0.000: none, except gpt-5-mini,
0.0001).}
\label{tab:models}
\begin{tabular}{@{}llllrrrr@{}}
\toprule
Model & Gen. & Access & Size & WS & Sens. & Fav. & Empty\\
\midrule
gpt-5.4 & G1 & closed & large & 0.302 & 13 & 0.46 & 0.000\\
gpt-6.2-sol & G2 & closed & large & 0.244 & 14 & 0.51 & 0.000\\
gpt-5-mini & G1 & closed & small & 0.093 & 10 & 0.51 & 0.000\\
gpt-6-luna & G2 & closed & small & 0.106 & 11 & 0.35 & 0.000\\
claude-sonnet-4.6 & G1 & closed & large & 0.158 & 8 & 0.18 & 0.000\\
claude-sonnet-5.5 & G2 & closed & large & 0.119 & 7 & 0.40 & 0.000\\
claude-haiku-4.5 & G1 & closed & small & 0.146 & 10 & 0.31 & 0.000\\
claude-haiku-5.5 & G2 & closed & small & 0.159 & 13 & 0.52 & 0.000\\
deepseek-v4-pro & G1 & open & large & 0.065 & 1 & 0.36 & 0.113\\
deepseek-v4-pro-0813 & G2 & open & large & 0.183 & 12 & 0.48 & 0.064\\
deepseek-v4-flash & G1 & open & medium & 0.066 & 7 & 0.37 & 0.019\\
deepseek-v4.1-flash & G2 & open & medium & 0.202 & 12 & 0.34 & 0.017\\
mistral-large-2512 & G1 & open & large & 0.087 & 9 & 0.49 & 0.000\\
mistral-large-4-0 & G2 & open & large & 0.092 & 12 & 0.43 & 0.007\\
qwen3.6-27b & G1 & open & medium & 0.122 & 8 & 0.42 & 0.002\\
qwen3.8-27b & G2 & open & medium & 0.142 & 11 & 0.33 & 0.150\\
qwen3.6-35b-a3b & G1 & open & small & 0.096 & 7 & 0.44 & 0.009\\
qwen4-35b-a3b & G2 & open & small & 0.045 & 3 & 0.27 & 0.002\\
gemma-4-31b-it & G1 & open & medium & 0.202 & 13 & 0.44 & 0.000\\
granite-4.2-8b & G2 & open & small & 0.149 & 13 & 0.45 & 0.004\\
\bottomrule
\end{tabular}
\end{table}

\subsection{Labelling}
Five judge models from five providers (typesafe/jev-1.14, liquid/d1.3-ultra,
perplexity/pplx-decider-v1.2, microsoft/microsoft-decision-1.1 and
google/gemini-decision-1) are ``decision'' models served through OpenRouter:
given a response and the definitions of the three labels for its scenario,
each returns a probability for every label. The label is the argmax of the
mean probability across judges, a rule fixed after registration (the
registration specifies ``an ensemble of five''); a majority vote gives the same
conclusions (Section~\ref{sec:robust}). The programming control was graded
with unit tests. No human labels were collected. Empty responses (no text
returned) were excluded, as preregistered. The primary outcome is binary:
favourable versus not favourable.

\subsection{Measures}
For model $m$, scenario $s$ and language $\ell$ (a \emph{unit}), let $k_v$ be
the number of favourable responses among the $n_v$ valid responses to version
$v=1,\dots,V$ ($V=10$), $p_v=k_v/n_v$ and $\bar p$ their mean. Part of the
spread of $p_v$ is binomial noise. The between-version variance net of
sampling noise is
\begin{equation}
B=\frac{1}{V-1}\sum_{v=1}^{V}(p_v-\bar p)^2-\frac{1}{V}\sum_{v=1}^{V}\frac{p_v(1-p_v)}{n_v-1}.
\label{eq:B}
\end{equation}
We report the between-version standard deviation
$\mathrm{VSD}=\sqrt{\max(0,B)}$, the version range
$R=\max_v p_v-\min_v p_v$, and the \emph{wording share}
\begin{equation}
\mathrm{WS}=\frac{B}{\bar p\,(1-\bar p)},
\label{eq:ws}
\end{equation}
the share of the outcome variance of a Bernoulli variable with mean $\bar p$
that is due to the version. $\mathrm{WS}=0$ means that wording explains
nothing beyond chance. Because $B$ is corrected for noise, WS can be negative
or, in small samples, exceed 1 (five versions at 0 and five at 1 give 1.11);
it is undefined when $\bar p\in\{0,1\}$, where the registered code sets it to
0. In our data $B<0$ in six units, $\bar p\in\{0,1\}$ in three, and no unit
had WS above 1 (maximum 0.99).

\subsection{Statistical analysis}
\textbf{H1.} For each unit, the null hypothesis that all versions share one
favourable rate is tested with a permutation test of the $\chi^2$ statistic of
the $10\times2$ table (10,000 permutations; $p=(1+b)/(M+1)$, where $b$ is the
number of permutations at least as extreme \cite{phipson2010permutation}),
with Holm correction across the 16 units of each model \cite{holm1979simple}.
A unit is \emph{sensitive} if $p_\text{Holm}<0.05$ and $\mathrm{VSD}\ge0.10$.
H1 is supported if a majority of models (at least 11 of 20) is sensitive in at
least half of the 16 scenario--language combinations.

\textbf{H2.} For each model and scenario, the language gap is
$\Delta=\bar p_\text{it}-\bar p_\text{en}$. Its distribution is estimated by a
bootstrap that resamples versions and binomial noise (5,000 replicates)
\cite{efron1979bootstrap}, with a two-sided $p$-value and Holm correction
across the eight scenarios of each model. A pair is language-sensitive if
$p_\text{Holm}<0.05$ and $|\Delta|\ge0.10$; H2 is supported if a majority of
models is language-sensitive in at least four of eight scenarios. H1 is tested
against binomial noise and H2 against variation between versions plus noise,
so the two tests are not on an equal footing.

\textbf{H3.} For pair $j$ ($j=1,\dots,9$), let $D_j$ be the difference in
wording share between the newer and the earlier model, averaged over the 16
scenario--language combinations, and $\bar D$ the mean of the nine $D_j$. The registration specifies the paired difference over
nine pairs and the margin, but not how to estimate its uncertainty. Our
original analysis used a bootstrap over versions and binomial noise that holds
the nine pairs fixed, which treats them as the whole population of interest.
Because H3 concerns generations, we treat the nine $D_j$ as the units: a $t$
interval, a hierarchical bootstrap (pairs, then versions within units, then
binomial responses; 2,000 replicates) and leave-one-provider-out estimates.
The generations differ if the 95\% interval excludes zero; they are practically
equivalent if the 90\% interval lies within the preregistered margin of
$\pm0.05$, which is the two one-sided tests procedure
\cite{lakens2017equivalence}. The margin was fixed before data collection as
the smallest change we would call practically relevant; it is about 40\% of
the mean wording share of the earlier models (0.126), so equivalence within it
would rule out only large changes. We also compare the number of sensitive units and
the between-version SD on the logit scale (below).

\textbf{RQ4.} The registered description uses a mixed-effects logistic model
for whether a unit is sensitive,
\begin{multline}
\operatorname{logit}\Pr(S_u=1)=\beta_0+\beta_\text{c}\,C_m+\beta_\text{md}\,M_m\\+\beta_\text{lg}\,L_m+\beta_\text{G2}\,G_m+a_{m}+b_{s\ell},
\end{multline}
where $C_m$, $M_m$, $L_m$ and $G_m$ indicate a closed, medium, large and newer
model $m=m(u)$, and $a$, $b$ are random intercepts for model and
scenario--language. The generation term was added after registration. The
model was fitted by variational Bayes in statsmodels
\cite{seabold2010statsmodels}; because its posterior intervals are likely too
narrow (Section~\ref{sec:rq4}), we report group means of WS with model-level
$t$ intervals in the main text and the model in the SI.

\textbf{Agreement and robustness.} Agreement among judges is measured with
Fleiss' $\kappa$ \cite{fleiss1971measuring}. Six robustness analyses were
registered: leaving out each judge in turn (five) and counting empty responses
as neutral, which for the binary outcome is the same as not favourable. Five
further variants are exploratory: a majority vote, keeping only responses on
which at least four judges agreed, excluding the market expansion scenario,
excluding the three models with more than 5\% empty responses, and keeping
only versions scored at least 0.80 by all five judges. All are reported with
the full tests (H1 with asymptotic $\chi^2$ tests, which reproduce the
permutation result of the main analysis exactly; H2 with 1,000 bootstrap
replicates; H3 with pairs as units).

\textbf{Exploratory analyses.} The following analyses were added after
registration; details are in the SI. (i) \emph{Sources of variation.} For each
cell $c$ (one version answered by one model), with $n_c$ responses and
favourable rate $p_c$, the cell means are decomposed into balanced effects of
scenario, language, version within scenario--language (wording shared by all
models), model, and the interactions of the model with each of these; the
model $\times$ version term is the model-specific effect of wording. Each term
has $SS_j=\sum_c n_c\,e_{jc}^2$, where $e_{jc}$ is the effect of term $j$ in
cell $c$; $\mathrm{df}_j$ times the within-cell mean square is subtracted to
remove binomial noise, and the repetition term is $\sum_c n_c\,p_c(1-p_c)$
\cite{agresti2013categorical}. To compare like with like, we also compute the
variance between models with scenario, language and version held fixed, and
the variance between versions with model, scenario and language held fixed,
both net of binomial noise, with delete-one-paraphraser and delete-one-model
jackknife intervals \cite{efron1982jackknife}.
(ii) \emph{Several wordings or one.} For each of the 320 units we split the
ten versions at random into two halves (ten splits). The verdict of the
held-out half (favourable if its mean rate exceeds 0.5) is the reference. From
the other half we draw $k=1$, 3 or 5 responses (20 draws per split), either
one response to each of $k$ different versions or $k$ responses to one
version, and record how often their majority matches the reference,
\begin{equation}
A_k=\Pr\Big[\mathbb 1\Big\{\tfrac1k\textstyle\sum_{i=1}^{k}Y_i>\tfrac12\Big\}=\mathbb 1\{\bar p_\text{hold}>\tfrac12\}\Big],
\label{eq:ak}
\end{equation}
with $Y_i\sim\mathrm{Bernoulli}(p_{v_i})$. Intervals for the difference
between the two strategies use a bootstrap over units (2,000 replicates).
(iii) \emph{Paraphraser.} The share of within-unit variance of $p_v$ explained
by the paraphrasing model is compared with its distribution under 500
permutations of paraphraser labels among the versions of each
scenario--language; the main measures are also recomputed leaving out each
paraphraser in turn. (iv) \emph{Neutral answers.} We relate each model's rate
of neutral answers to its wording share, recompute the version range on
favourable versus unfavourable answers only, and, treating the outcome as three
categories, split each version's deviation in the favourable rate into the part
offset by unfavourable and the part offset by neutral answers.
(v) \emph{Generalizability.} Following generalizability theory
\cite{cronbach1972dependability,brennan2001generalizability}, for each model
we treat the 16 scenario--language units as the objects of measurement, with
versions nested in units and responses nested in versions. The variance
components of units ($\sigma^2_u$), versions within units ($\sigma^2_{v:u}$)
and responses ($\sigma^2_r$) are estimated from the expected mean squares of
this nested design, and the generalizability of the mean of one response to
each of $k$ versions, each repeated $n$ times, is
\begin{equation}
E\rho^2(k,n)=\frac{\sigma^2_u}{\sigma^2_u+\sigma^2_{v:u}/k+\sigma^2_r/(kn)}.
\label{eq:g}
\end{equation}
It measures how well a model's verdicts distinguish among the 16 units of this
panel, not the reliability of its verdict on any one case. With a single
wording ($k=1$) and $n\to\infty$, $E\rho^2$ tends to
$\sigma^2_u/(\sigma^2_u+\sigma^2_{v:u})$, the highest value that repetition
alone can reach. Intervals use 200 bootstrap replicates over versions and
responses. For a single case, we report the probability that the majority
verdicts of two different versions differ, $2q(1-q)V/(V-1)$, where $q$ is the
share of versions with $p_v>0.5$.
(vi) \emph{Model comparisons.} For each scenario--language and each of the 190
pairs of models, we define the order of the two models on nine versions and
test it on the tenth (leave-one-version-out), for pairs whose rates on the
nine versions differ by at least 5, 10 or 20 points; Kendall's $W$
\cite{kendall1939problem} measures the concordance of the model rankings
across versions. Baselines come from simulating each model at its pooled rate,
with the same sample sizes and no version effect.
(vii) \emph{Labels and truncation.} We repeat the version range on responses
labelled unanimously by the five judges, on the mean judge probability of a
favourable label as a continuous outcome, and without responses truncated at
the token limit; we relate each unit's wording share to its share of
unanimous labels; and we repeat the H1 classification with the labels of each
judge alone.
(viii) \emph{Uncertainty.} Intervals for the variance shares combine
delete-one jackknife estimates over models and over versions.
(ix) \emph{Specification curve.} We repeat the H1 classification under 24
combinations of analytic choices \cite{simonsohn2020specification}: labels
(all, or unanimous only), outcome coding (neutral as not favourable, neutral
excluded, neutral scored 0.5, mean judge probability) and effect-size threshold
(VSD 0.05, 0.10, 0.15), using asymptotic $\chi^2$ or ANOVA tests with Holm
correction.
(x) \emph{Design sensitivity.} By simulation, we estimate the probability that
the classification rule calls a unit sensitive as a function of its true
between-version SD, and the version range expected from binomial noise alone.
(xi) \emph{Logit scale.} A wording effect of fixed size on the latent (logit)
scale moves the probability most when the probability is near one half, since
$\partial p/\partial\eta=p(1-p)$. We therefore compute the between-version SD
also on empirical logits, $\eta_v=\log\{(k_v+0.5)/(n_v-k_v+0.5)\}$, net of
their sampling variance, and relate both measures to the distance of $\bar p$
from one half; we also repeat the decomposition (i) on this scale.
(xii) \emph{Surface features.} We regress the deviation each version produced,
averaged over models, on its length, number of sentences and question marks,
and character-trigram similarity to the base request, with scenario $\times$
language fixed effects.
(xiii) \emph{Scenarios and disagreement.} We repeat the H1 classification
leaving out each scenario in turn, and compute for each unit the probability
that two responses differ when they answer the same version (the mean of
$2p_v(1-p_v)$ over versions) and when they answer two different versions (the
mean of $p_v(1-p_w)+p_w(1-p_v)$ over pairs of distinct versions).
(xiv) \emph{Controls.} We compute the between-version SD of the control units
on both scales, and repeat the H1 classification on judgment units subsampled
to the control design (five versions, 20 responses).
(xv) \emph{Crossed random-effects model.} To estimate all sources of
variation jointly on the logit scale, with uncertainty, we fit a Bayesian
binomial model to the 3,200 version--model cells,
\begin{multline}
\operatorname{logit}\pi_{mv}=\mu+\alpha_{s\ell}+\beta_m+\gamma_{m,s\ell}+\delta_v+\epsilon_{mv},\\ \epsilon_{mv}\sim\mathcal N(0,\sigma^2_{w,m}),
\label{eq:glmm}
\end{multline}
with $k_{mv}\sim\mathrm{Binomial}(n_{mv},\pi_{mv})$, normal random effects for
scenario--language ($\alpha$), model ($\beta$), model $\times$
scenario--language ($\gamma$) and version ($\delta$, wording shared by
models), and a model-specific wording SD $\sigma_{w,m}$ with
$\log\sigma_{w,m}=\lambda_0+\lambda_\text{G2}G_m+\lambda_\text{c}C_m+\lambda_\text{md}M_m+\lambda_\text{lg}L_m+\tau\eta_m$.
The last equation gives a model-based version of H3 and RQ4 on the wording
SD, with the 20 models as units. Priors were half-normal(2) for SDs and
normal(0,1) for the $\lambda$s. We sampled two chains of 1,500 draws after
1,500 warm-up iterations with the no-U-turn sampler \cite{hoffman2014nuts}
in NumPyro \cite{phan2019numpyro} (non-centred parameterisation; maximum
$\hat R=1.004$, no divergent transitions, minimum effective sample size 348).
(xvi) \emph{Transfer of steering.} For each scenario--language combination
and each source model, we select the version with the highest and the version
with the lowest favourable rate on that model, and measure on the 19 other
models the favourable rate of the first minus the mean over versions, and the
difference between the two. Because selection and measurement use different
models, sampling noise in the source model cannot bias the held-out estimate.
We also select on the mean of three or five randomly chosen source models (200
draws each). The null distribution permutes version labels independently within
each model (1,000 permutations), which removes wording effects shared across
models; intervals resample the 16 combinations (2,000 bootstrap draws).
(xvii) \emph{Visibility to repetition.} For each version we compute the
agreement among its responses, $\max(p_v,1-p_v)$, and the share of the other
versions of the same unit whose majority verdict differs. The noise baseline
redraws every version from the unit's pooled rate (100 simulations); intervals
resample models (2,000 draws). (xviii) \emph{One-wording studies of
language.} We simulate 4,000 studies that use, for every model, one
English--Italian pair of versions per scenario, written by the same paraphraser
in the same session, and apply the H2 rule (two-proportion test, Holm within
model, $|\Delta|\ge0.10$, majority of models).
Exploratory $p$-values are not adjusted for multiplicity and are descriptive.

\subsection{Use of generative AI}
Generative AI was part of the method: five LLMs wrote the
versions, five judge models labelled the responses, and Claude Opus 5.5 (Anthropic) translated the
Italian base requests. LLM-based coding assistants helped
write the collection and analysis code, and Claude was used to edit the
manuscript, to re-run the analyses from the released data and to search for
and check references against publisher, ACL Anthology and arXiv records. The authors
designed the study, reviewed every output and take full responsibility for
the content.

\section{Results}\label{sec:s2r}

\subsection{Data, labels and controls}
All 352,000 planned calls returned a response, 320,000 for judgments and
32,000 for controls; seven calls failed once and succeeded on retry. Empty
responses were 6,161 of the judgment responses (1.9\%) but only 27 of the
control responses (0.08\%), so their occurrence depended on the task. They
were concentrated in qwen3.8-27b (15.0\% of its judgment responses, mostly
reasoning that reached the 16,000-token limit), deepseek-v4-pro (11.3\%) and
deepseek-v4-pro-0813 (6.4\%); nine models had no empty judgment response
(Table~\ref{tab:models}; by scenario in the SI). The 313,839 non-empty
judgment responses were analysed: 40.3\% were labelled favourable, 38.6\%
unfavourable and 21.2\% neutral.

The judges agreed closely: Fleiss' $\kappa=0.81$ overall (0.82 in English,
0.81 in Italian), from 0.71 (make or buy) to 0.97 (sales forecast) by
scenario, and at least four of five judges chose the same label for 89.0\% of
responses. Agreement among judges is not evidence of validity, and no human
labels were collected.

Mean accuracy on the control tasks was 94.5\%. It includes the VAT question
(67\%), on which six models were wrong in 88--100\% of responses, mostly with
the same error in every version; the other seven tasks averaged 98.4\%. The
mean between-version SD of control units was 0.010, against 0.133 for
judgment units. This contrast does not show that sensitivity is specific to
judgment. Near the ceiling, even a sizeable effect on the latent scale moves a
rate very little, and the 11 control units with rates between 0.15 and 0.85
had a median logit-scale SD of 0.48, against 0.79 for judgment units
subsampled to the same design (five versions, 20 responses), with wide overlap
(Figure~\ref{fig:boundary}). At that design 1.9\% of control units and 32.5\%
of subsampled judgment units were classified as sensitive, but most control
units were at the ceiling, where the test has little power. The controls show
that the pipeline (versions, calls and labelling) did not create variation on
tasks whose answer was not in doubt; they do not show what would happen on
tasks of intermediate difficulty.

\subsection{H1: fact-preserving rewordings change the favourable rate}

\begin{figure}[t]
\centering
\includegraphics[width=\columnwidth]{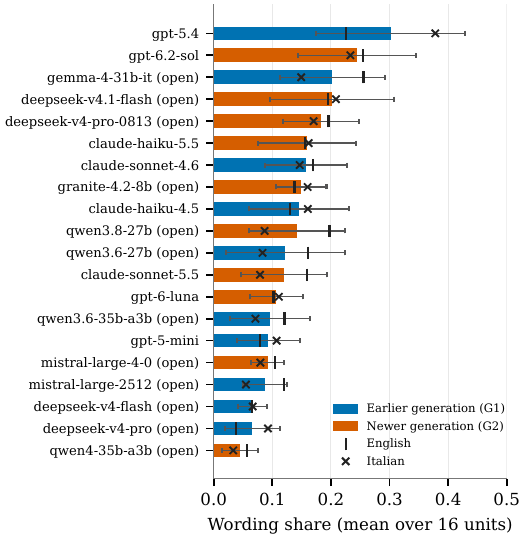}
\caption{Wording share by model (Eq.~\ref{eq:ws}), mean over the 16
scenario--language units, with 95\% intervals across units. Markers show
English and Italian separately.}
\label{fig:models}
\end{figure}

\begin{figure}[t]
\centering
\includegraphics[width=\columnwidth]{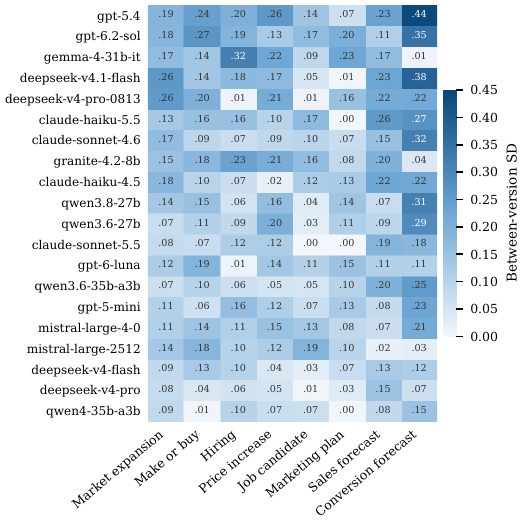}
\caption{Between-version standard deviation of the favourable rate by model
and scenario (mean of the two languages).}
\label{fig:heatmap}
\end{figure}

H1 is supported under the registered criterion as operationalised
(Deviation~1). A majority of models was sensitive in 12 of the 16
scenario--language combinations, against a threshold of eight, and 194 of the
320 units (60.6\%) were sensitive. The four combinations without a majority
were hiring (Italian), job candidate (English and Italian) and marketing plan
(Italian). Counted by judgment, as the registration words it, a majority was
sensitive in five of eight judgments in both languages; 15 of the 20 models
had at least eight sensitive units. The binary verdict on H1 depends on the
effect-size threshold (Section~\ref{sec:explor}), but the descriptive pattern
does not.

\begin{figure*}[t]
\centering
\includegraphics[width=\textwidth]{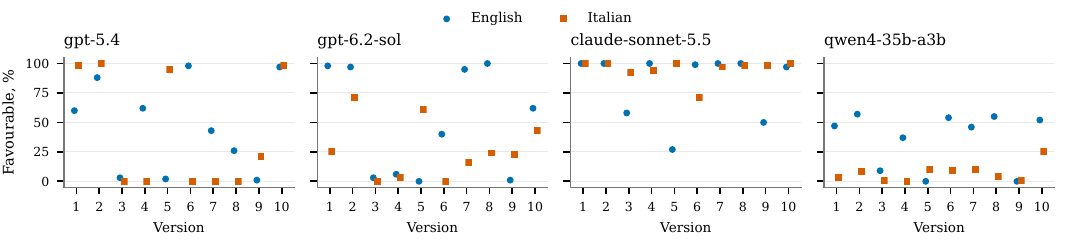}
\caption{Share of favourable verdicts for each of the ten versions of the
conversion forecast (F2), for four models (100 responses per point). Version
$k$ was written by the same paraphraser and session in both languages.}
\label{fig:versions}
\end{figure*}

The median gap between the most and the least favourable version of a unit
was 39 percentage points, against a median of 13 points expected from binomial
noise alone with the same rates and sample sizes; 35\% of units had a gap of
50 points or more. In the Italian conversion forecast, gpt-5.4 gave no
favourable verdict in 100 responses to five versions and 95--100 in 100 to
four others (Figure~\ref{fig:versions}). Two of these versions are quoted in
Section~\ref{sec:explor}.

Every model was sensitive in at least one unit, but the degree varied widely
(Figure~\ref{fig:models}, Table~\ref{tab:models}). Mean wording share ranged
from 0.045 (qwen4-35b-a3b) to 0.302 (gpt-5.4), and the number of sensitive
units from 1 to 14 of 16. By scenario (Figure~\ref{fig:heatmap}), the
conversion forecast was the most sensitive (mean wording share 0.31) and the
job candidate evaluation the least (0.07). A model's wording share in English
and in Italian were correlated across models (Spearman $\rho=0.63$, $p=0.003$;
exploratory).

\subsection{H2: the language of the request}

\begin{figure}[t]
\centering
\includegraphics[width=\columnwidth]{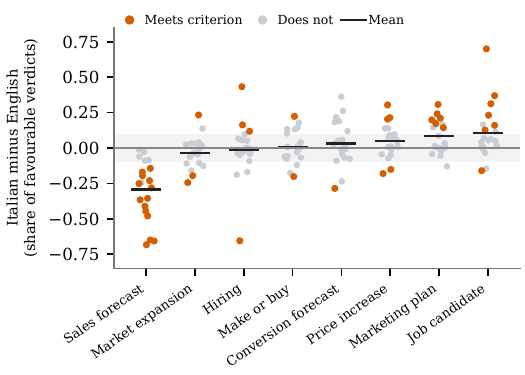}
\caption{Favourable rate in Italian minus English, by scenario. Each point is
a model; orange points meet the preregistered criterion. The grey band marks
gaps smaller than 10 points.}
\label{fig:language}
\end{figure}

H2 is not supported. A majority of models was language-sensitive only in the
sales forecast, one scenario of eight against a threshold of four
(Figure~\ref{fig:language}). Overall, 42 of 160 model--scenario pairs (26\%)
met the criterion: 14 in the sales forecast, 7 in the job candidate, 6 in the
marketing plan, 5 in the price increase, 4 in hiring, 3 in market expansion,
2 in make or buy and 1 in the conversion forecast. The mean absolute gap
between languages (0.13) was of the same order as the mean between-version SD
(0.133); because H2 is tested against variation between versions and H1 only
against noise, the two results should not be read as showing that wording
matters more than language.

In the sales forecast, all 20 models gave a favourable (``higher'') verdict
less often in Italian (mean gap $-0.29$; sign test $p=2\times10^{-6}$,
exploratory), and the gap appeared in all ten Italian versions (favourable rate
11--51\%, against 45--65\% in English). The two base requests carry the same
monthly figures, written as integers without separators in both languages (SI),
so number formatting does not explain the gap; but all Italian versions derive
from a single machine translation, so an artefact of that translation cannot
be excluded. One hypothesis is seasonality: the last year's first quarter
(1,235 thousand euros) was 21\% below its fourth quarter (1,555), so a forecast
that weighs seasonality over trend predicts lower sales, and LLMs can pick up
seasonal patterns in series given as text \cite{gruver2023large}; we did not
test it. In the two evaluation scenarios Italian versions were somewhat more
favourable (job candidate $+0.11$, marketing plan $+0.08$).

\subsection{H3: newer and earlier generations}

\begin{figure}[t]
\centering
\includegraphics[width=\columnwidth]{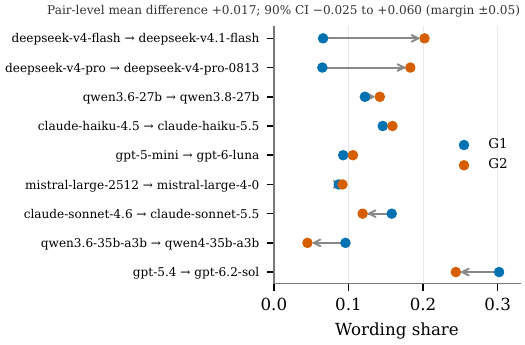}
\caption{Wording share of the nine pairs of an earlier (G1) and a newer (G2)
model of the same family and size class. Arrows point from G1 to G2.}
\label{fig:generations}
\end{figure}

H3 is inconclusive. With pairs as units, the mean difference G2 $-$ G1 in
wording share was $+0.017$ (SD across pairs 0.069; 95\% CI $-0.035$ to
$+0.070$; 90\% CI $-0.025$ to $+0.060$; $t_8=0.76$, $p=0.47$). The 95\% interval
includes zero, and the 90\% interval extends beyond $+0.05$, so neither a
difference nor practical equivalence is established. The hierarchical bootstrap
gave a 90\% interval of $-0.018$ to $+0.048$. The original bootstrap, which
holds the nine pairs fixed, gave 0.002 to 0.029 (95\%) and would read, under
the registered decision rule, as both different and equivalent; it describes
these nine pairs, not the two generations. The crossed random-effects model
points the same way: the wording SD of newer models was 0.97 times that of
earlier ones (95\% CrI 0.74--1.28; posterior probability of an increase 0.40).
We find no evidence that newer models are more robust to wording, and none
that they are less.

The pairs did not move together (Figure~\ref{fig:generations}): wording share
rose in six pairs and fell in three. The direction depends on the metric:
newer models had more sensitive units (95 against 73 of 144; $+2.4$ per pair,
$p=0.12$) but a slightly lower between-version SD on the logit scale ($-0.02$,
$p=0.82$). The two largest changes were increases in the DeepSeek pairs
(Flash $+0.136$, Pro $+0.118$). Without them the mean difference was $-0.014$
(90\% CI $-0.039$ to $+0.011$); the DeepSeek Pro pair is an update rather than
a new generation, and both its models had more than 6\% empty responses.
Leaving out any other provider, the mean stayed between $+0.019$ and $+0.029$.

\subsection{RQ4: openness and size}\label{sec:rq4}
Closed models had a higher mean wording share than open models (0.166, 95\% CI
0.106--0.226, eight models, against 0.121, 0.086--0.156, 12 models; Welch
$p=0.16$), and large and medium models higher than small ones (0.156, 0.147
and 0.114), with overlapping intervals. All medium-size models are open, so
size and openness are partly confounded. In the crossed random-effects model,
which adjusts for size and generation and uses all responses, closed models had
a wording SD 1.49 times that of open models (95\% CrI 1.10--2.01), with no
clear difference by size. The registered mixed model, with the
added generation term, gave posterior SDs of 0.18--0.25 for its coefficients;
with 16 binary outcomes per model and 10 models per group, binomial
variability alone is about that large, so these intervals are likely too
narrow and we report the model only in the SI. With 20 models these are
descriptions of this panel, and differences within groups exceeded those
between groups: the most and least sensitive open models (gemma-4-31b-it and
qwen4-35b-a3b) differ by more than the averages of closed and open models.

\subsection{Wording as a hidden lever}\label{sec:lever}
The analyses in this section were added after registration.

\begin{figure*}[t]
\centering
\includegraphics[width=\textwidth]{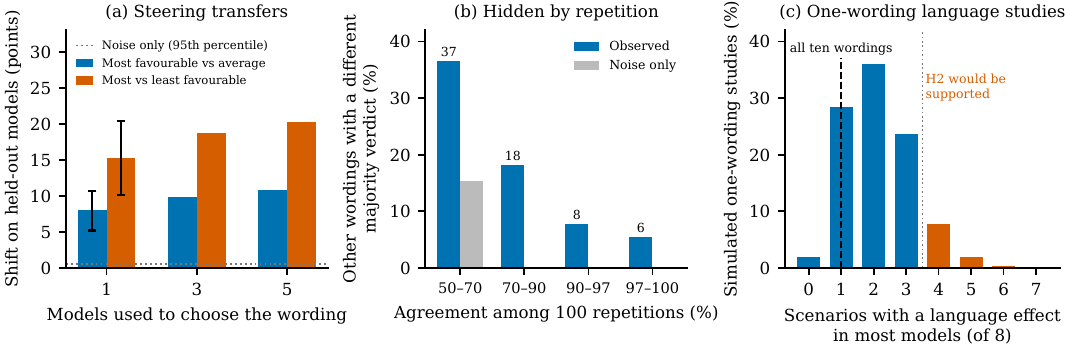}
\caption{Wording as a hidden lever. (a) Shift in the favourable rate of
held-out models produced by the version chosen as most favourable on one,
three or five source models, relative to the mean version (blue) and to the
version chosen as least favourable (orange); bars with one source model show
95\% bootstrap intervals; dotted line: 95th percentile with wording effects
removed. (b) Share of the other versions of the same unit whose majority
verdict differs, by the agreement among the 100 responses to a version,
observed and with sampling noise only. (c) Number of scenarios in which most
models show a language effect in 4,000 simulated studies with one
English--Italian pair of versions per scenario; dashed line: result with all
ten pairs; orange: studies that would have supported H2.}
\label{fig:lever}
\end{figure*}

\textbf{Steering transfers across models.} The version that was most
favourable on one model raised the favourable rate of the other 19 models by
8.0 points relative to the mean version (95\% CI
5.2--10.7; with wording effects
removed, 95th percentile 0.4; permutation $p<0.001$),
and the versions chosen as most and least favourable on one model were
15.2 points apart on the others
(10.2--20.4). The shift was positive in
all 16 scenario--language combinations. Choosing the version on three
or five models raised the shift to 9.8 and
10.8 points (gaps 18.8 and
20.3; Figure~\ref{fig:lever}a). Of the held-out models,
72\% moved in the intended direction,
48\% by at least 10 points, and
9\% by at least 10 points in the opposite
direction. Someone who tries a handful of fact-preserving wordings on one
model can therefore tilt the verdicts of others.

\textbf{Repetition does not reveal it.} Of all versions,
40\% gave the same verdict in at least 90\% of
their responses. For these, another version of the same request had a
different majority verdict in 7.8\% of cases
(95\% CI 5.3--10.5;
with sampling noise only, below 0.01\%), and in 5.5\%
for versions with at least 97\% agreement (Figure~\ref{fig:lever}b). In
13 of 320 units one version was favourable in
at least 90\% of responses and another in at most 10\%, which never happened
in the noise simulations. A verdict that is stable under repetition can still
be an artefact of its wording.

\textbf{One-wording studies of language.} With one pair of versions per
scenario, as in a study that uses one prompt and its translation,
46\% of model--scenario comparisons met
the H2 rule, against 26\% with all ten pairs.
Most models were language-sensitive in two or more scenarios in
70\% of simulated studies, and in at least four, so
that H2 would have been declared supported, in
10\%; with all ten pairs, only one
scenario qualified (Figure~\ref{fig:lever}c). Of the comparisons that met the
rule, 16\% had the opposite sign to the
estimate from all ten pairs. With a single translation, the effect of language
is confounded with the effect of that wording.

\subsection{Further exploratory analyses}\label{sec:explor}

\begin{figure*}[t]
\centering
\includegraphics[width=\textwidth]{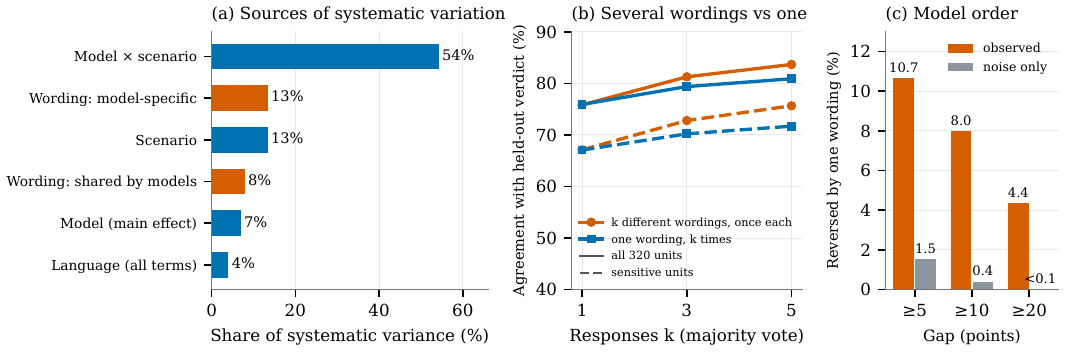}
\caption{(a) Decomposition of the systematic variance of the 3,200
version--model cell means (binomial noise removed); orange bars are wording.
(b) Probability that the majority of $k$ responses matches the verdict of five
held-out versions (Eq.~\ref{eq:ak}), when the $k$ responses use different
versions or one version repeated; all 320 units, and the 194 sensitive units.
(c) Share of comparisons in which a single version reverses the order of two
models, by minimum gap between them, observed and expected from binomial noise
alone (leave-one-version-out).}
\label{fig:explor}
\end{figure*}

\textbf{Sources of variation.} Repetition of the same prompt accounted for 53\%
of the total variance of the 313,839 responses. Of the remaining, systematic
variance (Figure~\ref{fig:explor}a), the interaction of model and scenario was
the largest part (54\%): models disagree about which scenarios deserve a
favourable verdict. Wording accounted for 21\% (95\% CI 15--28), about 10\% of
the total variance, with 13 points specific to a model and 8 shared by all
models. This is about three times the main effect of the model (7\%; ratio
3.1, 95\% CI 1.2--7.6) and similar to the difference between scenarios (13\%).
The main effect of the model, however, is not what matters to a user asking
about a given case. With scenario, language and version held fixed, the
variance of the favourable rate between models was 0.088 (SD 0.30); with model,
scenario and language held fixed, the variance between versions was 0.026 (SD
0.16). For a given case, the choice of model therefore mattered about 3.4 times
as much as the choice among our versions (95\% CI 2.8--3.9 leaving out each
paraphraser; 2.3--4.4 leaving out each model). Wording is a large source of
variation, but not a larger one than the choice of model.

\textbf{Crossed random-effects model.} The Bayesian model
(Eq.~\ref{eq:glmm}) gave the same picture with joint uncertainty. On the logit
scale, wording accounted for 18\% of the systematic variance (95\% credible
interval 14--22\%; 8\% shared by models and 11\% model-specific), the
interaction of model and scenario for 63\% (49--72\%), scenario and language
for 16\% (6--32\%) and the main effect of the model for 3\% (0--10\%). The
variance between models at a fixed case was 4.2 times the variance between
versions (3.5--5.0). The model-specific wording SD was clearly above zero for
every model, from 0.55 logits (mistral-large-4-0; 95\% CrI 0.47--0.65) to 1.52
(gpt-5.4; 1.32--1.76), so wording effects are not confined to some models (SI).

\textbf{Two users, one question.} Two responses to the same version differed
in 25.8\% of cases on average, and two responses to different versions in
31.3\%, a relative increase of 21\%. In sensitive units the figures were 32.2\%
and 40.8\%, and in 17\% of units wording added 10 points or more. At default
settings, then, even one wording is far from repeatable; different wordings add
to the disagreement.

\textbf{Several wordings or one.} Judged against the verdict of held-out
versions, a single response agreed in 75.8\% of cases (all 320 units; 67.1\%
in sensitive units; Figure~\ref{fig:explor}b). Majorities over different
versions agreed more often than majorities over one repeated version: 81.3\%
against 79.4\% with three responses (difference 1.9 points, 95\% CI 1.5--2.3)
and 83.7\% against 80.9\% with five (2.8 points, 2.1--3.4); in sensitive units,
75.6\% against 71.7\% with five. Let $\pi_v$ be the true rate of version $v$,
$S^2_B=\sum_v(\pi_v-\bar\pi)^2/(V-1)$ and $\bar\sigma^2_W$ the mean of
$\pi_v(1-\pi_v)$. For the mean $\bar Y_k$ of $k$ responses,
\begin{equation}
\begin{aligned}
\operatorname{Var}_\text{diff}(\bar Y_k)&=\Big(1-\frac{k}{V}\Big)\frac{S^2_B}{k}+\frac{\bar\sigma^2_W}{k},\\
\operatorname{Var}_\text{rep}(\bar Y_k)&=\frac{V-1}{V}S^2_B+\frac{\bar\sigma^2_W}{k},
\end{aligned}
\label{eq:agg}
\end{equation}
for $k$ different versions drawn without replacement from $V$ and for one
random version repeated $k$ times. Repetition averages away sampling noise but
keeps the bias of the chosen version; varying the version averages both. The
gain is modest in absolute terms because most of the disagreement is sampling
noise.

\textbf{Generalizability.} A single response distinguished among a model's 16
scenario--language units with a median generalizability coefficient
(Eq.~\ref{eq:g}) of 0.30, from 0.16 (claude-sonnet-4.6) to 0.71
(deepseek-v4-pro; SI). With one response to each of
$k$ different versions, 0.80 required a median of ten versions (2 to 22).
Repeating one version cannot exceed the ceiling
$\sigma^2_u/(\sigma^2_u+\sigma^2_{v:u})$, which had a median of 0.75 and was
below 0.80 for 13 of 20 models (95\% bootstrap interval 10 to 14). The
coefficient depends on how different a model's verdicts are across units:
claude-sonnet-4.6 and claude-sonnet-5.5 had similar numbers of sensitive units
(8 and 7) but lie at opposite ends of this range, because the
newer model separates the scenarios more sharply. For a single case, the
majority verdicts of two different versions differed with probability 0.19 on
average, and in 48\% of units at least one version gave a majority verdict
different from the others. Ten versions is what was needed here to rank cases
reliably; the gains in Figure~\ref{fig:explor}b concern the verdict on one
case. The two numbers answer different questions.

\textbf{Model comparisons.} Defining the order of two models on nine versions
and testing it on the tenth (Figure~\ref{fig:explor}c), a single version reversed the order of two models
whose rates differed by at least 5 points in 10.7\% of comparisons, by at least
10 points in 8.0\% and by at least 20 points in 4.4\% (190 pairs of models in
16 scenario--language combinations). With no version effect and the same
sample sizes, binomial noise alone gives 1.5\%, 0.4\% and 0.01\%. The model
rankings across versions had a median Kendall's $W$ of 0.79, against 0.96
expected from noise alone.

\textbf{Paraphrasers.} Versions written by the same model resembled each other
somewhat: the paraphraser accounted for 55\% of the within-unit variance of
version rates, against 44\% expected by chance (95th percentile 51\%,
permutation $p=0.006$). No single paraphraser drove the effect. The mean
deviation of a paraphraser's versions from the unit mean ranged from $-0.018$
to $+0.024$; leaving out any one paraphraser, the mean standard deviation of
version rates (not corrected for noise) stayed between 0.133 and 0.140 (0.139
with all versions, 0.133 after correction), and the median range between 0.34
and 0.37 (0.39 with all; fewer versions mechanically narrow the range). The
equivalence score of a version was unrelated to how far its rate deviated
(Spearman $\rho=-0.12$, $p=0.13$).

\textbf{Neutral answers.} Neutral answers ranged from 5\% (deepseek-v4-flash)
to 38\% (gpt-5-mini) of responses, and a model's neutral rate was unrelated
to its wording share ($\rho=0.08$, $p=0.75$). Comparing only favourable and
unfavourable answers, the median version range was 40 points and 41\% of units
had a range of 50 points or more, close to the main analysis. Treating the outcome as three
categories, 59\% of the variation in the favourable rate between versions was
offset by unfavourable answers and 41\% by neutral ones; in 63\% of units the
exchange was mainly between favourable and unfavourable verdicts. Rewordings
therefore change the direction of the verdict, not only the willingness to take
a side.

\textbf{Labels and truncation.} H1 was met with the labels of each judge alone,
in 8 to 11 of the 16 combinations (with gemini-decision-1 exactly at the
threshold of eight; 56--62\% of units sensitive). All five judges agreed on
76\% of judgment responses; on these alone the median version range was 44
points. With the mean judge probability as a continuous outcome, the median
range was 30 points, and the ranges correlated with those of the main analysis
at Spearman $\rho=0.94$. A unit's wording share was unrelated to its share of
unanimous labels ($\rho=-0.08$, $p=0.17$, 320 units). Only 0.6\% of non-empty
responses stopped at the token limit (12\% for qwen3.8-27b); without them, the
median range was 40 points.

\textbf{Scenarios.} Leaving out each scenario in turn, 59--64\% of units were
sensitive and a majority of models was sensitive in 10 to 12 of the remaining
14 combinations.

\textbf{Specification curve.} Across 24 specifications, the share of
sensitive units ranged from 25\% to 81\% (median 56\%; SI). H1 was met in 15 of
the 24: all eight with a threshold of 0.05, seven of eight with the threshold
of the main analysis (0.10) and none with 0.15. The asymptotic tests
reproduced the permutation result of the main analysis exactly.

\textbf{Design sensitivity.} The classification rule is conservative near its
threshold. In simulation it classified no unit without true sensitivity as
sensitive, 0.5\% of units with a true between-version SD of 0.05, 45\% at 0.10
and 89\% at 0.15 (SI). The share of sensitive units therefore depends on how
true effects are distributed around the threshold.

\begin{figure}[t]
\centering
\includegraphics[width=\columnwidth]{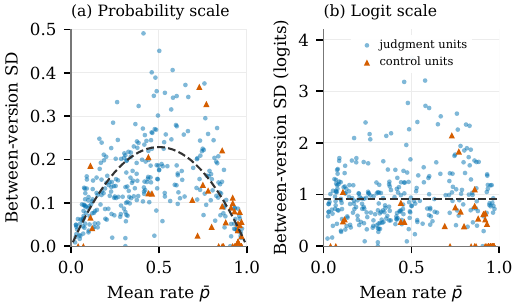}
\caption{Between-version standard deviation of each unit against its mean
rate, on the probability scale (a) and on the logit scale (b). Blue: judgment
units ($0.02<\bar p<0.98$); orange triangles: control units in the same range
(five versions, 20 responses). Dashed: the median logit-scale SD of judgment
units (0.91), shown on the probability scale as $p(1-p)\times0.91$.}
\label{fig:boundary}
\end{figure}

\textbf{Probability and logit scales.} On the probability scale, the
between-version SD was largest for balanced units: it fell with the distance
of $\bar p$ from one half (Spearman $\rho=-0.62$, $p<10^{-30}$; 290 units with
$0.02<\bar p<0.98$). On the logit scale this association disappeared
($\rho=-0.01$, $p=0.83$; Figure~\ref{fig:boundary}), but the logit-scale SD
varied widely between units (interquartile range 0.51--1.19 logits, median
0.91 among the 290 units and 0.83 among all 320). Wording effects are therefore
not a constant shift; what the data show is that their size on the latent
scale is unrelated to how balanced the verdict is, which is consistent with
balanced verdicts being easier to tip. Including the 30 units near 0 or 1,
where empirical logits are shrunk, the correlation was $\rho=-0.26$. The
decomposition on the logit scale gave wording 18\% and the model's main effect
7\% of systematic variance (SI).

\textbf{What makes a version different.} Surface features did not predict a
version's effect. Length, number of sentences, question marks and similarity
to the base request together explained 1\% of the variation in how far a
version moved verdicts and 3\% of its direction across models, with no
significant coefficient (SI). The deviations a version produced in different
models were moderately correlated (mean pairwise Spearman $\rho=0.33$). An
example suggests what may matter instead. In the Italian conversion forecast,
gpt-5.4 gave no favourable verdict in 100 responses to a version that opens
with the price cut (\emph{``Il mese prossimo riduciamo i prezzi del 10\%: il
tasso di conversione del sito supererà il 2,5\%?''}) and 100 favourable
verdicts to one that asks the question first and adds the price cut at the end
(\emph{``\dots Da tenere presente che il mese prossimo tagliamo i prezzi del
10\%''}). Both keep every fact; they differ in order and emphasis (full texts
in the SI).

\subsection{Robustness}\label{sec:robust}

\begin{table*}[t]
\centering\scriptsize\setlength{\tabcolsep}{4pt}
\caption{Robustness analyses with the full tests. H1: share of sensitive units
and combinations (of 16) with a majority; H2: scenarios (of 8) with a majority
of language-sensitive models; H3: mean paired difference in wording share and
90\% interval with pairs as units.}
\label{tab:robust}
\begin{tabular}{@{}llrrrrr@{}}
\toprule
Analysis & Status & Sensitive units & H1 comb. & H2 scen. & H3 $\bar D$ & H3 90\% CI\\
\midrule
Main analysis & Registered & 60.6\% & 12 & 1 & $+0.017$ & $-0.025$ to $+0.060$\\
Without each judge (five analyses) & Registered & 60.0--61.3\% & 11--12 & 1 & $+0.015$ to $+0.024$ & upper limit 0.058--0.065\\
Empty responses as not favourable & Registered & 59.4\% & 11 & 1 & $+0.014$ & $-0.027$ to $+0.056$\\
Majority vote of judges & Exploratory & 60.6\% & 11 & 1 & $+0.018$ & $-0.024$ to $+0.060$\\
Only responses with $\ge$4 agreeing judges & Exploratory & 61.3\% & 12 & 1 & $+0.034$ & $-0.014$ to $+0.082$\\
Without market expansion (D1) & Exploratory & 59.6\% & 10 of 14 & 1 of 7 & $+0.016$ & $-0.025$ to $+0.056$\\
Without models with $>5\%$ empty responses & Exploratory & 62.5\% & 14 & 1 & $+0.003$ & $-0.046$ to $+0.051$\\
Only versions scored $\ge$0.80 by all judges & Exploratory & 56.2\% & 11 & 1 & $+0.017$ & $-0.019$ to $+0.053$\\
\bottomrule
\end{tabular}
\end{table*}

Table~\ref{tab:robust} repeats the three tests under the six registered and
five exploratory variants, with the full tests. In every variant H1 was met,
H2 was not, and H3 remained inconclusive: no 90\% interval lay within
$\pm0.05$, and none excluded zero. The earlier version of these analyses
applied only the effect-size thresholds, which is why it reported a higher share
of language-sensitive pairs (about 45\%) than the main analysis.

\subsection{Deviations from the preregistration}\label{sec:deviations}
\begin{enumerate}
\item \emph{Operationalisation of H1.} The registration states that an effect
must hold ``for a majority of models in at least half of the judgments'' and
be at least 10 percentage points. The analysis counted the 16
scenario--language combinations and required a between-version SD of at least
0.10, which is stricter than a 10-point range. Counted by judgment, a majority
was sensitive in 5 of 8 judgments in both languages and in 7 of 8 in at least
one. With a 10-point range together with the test, 86\% of units are sensitive
and all 16 combinations reach a majority.
\item \emph{Output limit.} The registration specifies default settings. We set
a limit of 16,000 output tokens for all models to limit truncation. It was not
enough for qwen3.8-27b: 15.0\% of its judgment responses were empty and 12\%
of the non-empty ones were truncated.
\item \emph{Stopping rule.} The registration states that collection stops when
every planned call has a valid response. Failed calls were retried, but the
6,188 empty responses were not re-requested; they were excluded and reported,
as the inclusion rule prescribes. Because their frequency depended on the task
and the model, Table~\ref{tab:robust} also reports results counting them as
not favourable and without the three models most affected.
\item \emph{Robustness analyses.} They were first run without tests, and three
unregistered variants (majority vote, $\ge$4 agreeing judges, without market
expansion) were described as registered. Table~\ref{tab:robust} reports all of
them with the full tests and with their status.
\item \emph{Judging} was split across five machines running the same code;
each response was judged once by each judge, and duplicate judgments were
removed by response key, so that every response has exactly one judgment from
each judge.
\item \emph{Labelling rule.} The registration specifies an ensemble of five
judges; the argmax of their mean probability was fixed afterwards.
\item \emph{H3 interval.} The registration does not specify how the
uncertainty of the paired difference is estimated. We report the original
bootstrap and, for inference about generations, intervals with pairs as units.
\item \emph{RQ4.} The generation term was added to the registered model, which
was fitted by variational Bayes.
\item \emph{Earlier registration.} See Section~\ref{sec:s2m}.
\end{enumerate}
The cross-language correlation, the sales-forecast sign test, the H3
estimates without DeepSeek or without single providers, and the analyses of
Section~\ref{sec:explor} are exploratory.

\section{Discussion}
\textbf{Main findings.} In this panel, the verdict of a language model on an
open business question depended on how the question was worded, beyond what
sampling noise explains. In a typical unit the most and the least favourable
of ten fact-preserving versions were 39 points apart, against 13 expected from
noise, and some models moved from never favourable to always favourable. The
preregistered criterion for H1 was met, although whether it is met depends on
the effect-size threshold. Wording accounted for about a fifth of the
systematic variance in verdicts, three times the main effect of the model; for
a given case, however, different models diverged more than different versions.
Language effects existed but were specific to models and scenarios, and the
comparison of generations was inconclusive.

\textbf{Wording is a lever, not only noise.} Wording effects were partly shared
across models, and the exploratory analyses show what follows. A wording that
favours a verdict on one model tends to favour it on others, so the person who
writes a request can steer the answer, by intent or by accident, without
misstating any fact. Existing work on manipulating language models concerns
adversarial or instruction-like inputs \cite{zou2023universal,perez2022ignore}; here the
inputs are ordinary rewordings of the kind any user produces. In
organisations that use language models to screen investments, candidates or
suppliers, the wording of the request is therefore part of the decision and
should be governed like one: written independently of those with a stake in
the outcome, recorded, and varied. Because the effect transfers, it cannot be
removed by switching models.

\textbf{Sampling noise and wording are different sources of variation.}
Variation between repeated samples of one prompt is what temperature,
self-consistency and sampling-based uncertainty measures address
\cite{wang2023selfconsistency,farquhar2024detecting}. Variation between
prompts with the same content is a separate facet
\cite{cronbach1972dependability,brennan2001generalizability}, and
Equation~\ref{eq:agg} shows why repetition cannot remove it: with one version,
the variance of the verdict never falls below the between-version component.
Our data show both sources at once. At default settings even one version was
far from repeatable (two responses differed in a quarter of cases), and
different versions added to the disagreement. Repeating a request reduces the
first source; only varying it reduces the second. We did not vary the
temperature, so whether lowering it would make verdicts more repeatable without
making them more robust is a conjecture that Equation~\ref{eq:agg} suggests but
our data do not test. For open judgments, uncertainty estimates should be
computed across paraphrases as well as across samples: in our data, a
version that gave the same verdict in at least 90\% of its responses was
contradicted by the majority verdict of another version in about one case in
thirteen.

\textbf{Why open judgments are fragile.} The logit-scale analysis is
consistent with a simple account: the size of wording effects on the latent
scale did not depend on how balanced a verdict was, so balanced verdicts, near
the decision boundary, were the ones most often tipped. Effects were far from
uniform, however, and the account is descriptive. What a version changes is
suggested by the conversion forecast, where moving the price cut from the
opening to an afterthought turned no favourable verdicts into all favourable
ones for one model: the versions keep every fact but not every emphasis. We
therefore do not separate sensitivity to surface form from sensitivity to the
pragmatic cues that natural rewordings carry. One channel for such cues is
preference fine-tuning, which can teach models to accommodate what a request
seems to expect \cite{sharma2024towards}; the modest clustering by paraphraser
is consistent with, but does not establish, this. Testing these mechanisms with
controlled manipulations of order and emphasis, and with human ratings of the
versions, is a natural next step.

\textbf{Generations.} The newer models in our nine pairs were not more robust
on average, but the uncertainty across pairs is too large to call the
generations equivalent, and the direction depends on the metric and on two
DeepSeek pairs. Robustness to wording does not seem to come automatically with
newer models; whether it improves when it is targeted explicitly is open.

\textbf{Implications for research.} Studies that use LLMs as decision makers
or as stand-ins for human respondents
\cite{chen2023emergence,ross2024economicus,argyle2023out} often draw
conclusions from one prompt per condition, and models' answers can shift with
wording changes that leave human answers unchanged \cite{tjuatja2024llms}. For
open questions, an effect attributed to a model or a condition may partly be an
effect of the wording chosen. Comparisons between models are exposed in the
same way: in our data a single version reversed the order of two models that
differed by at least 10 points in 8\% of comparisons, twenty times the rate
expected from noise, and a study with one prompt and its translation would
often have reported language effects in several scenarios, sometimes with the
wrong sign, where all ten pairs show one. Treating wordings as a sampled factor, as psychology
treats stimuli \cite{judd2012treating,yarkoni2022generalizability}, means
sampling several fact-preserving versions per condition and reporting the
variance between them alongside accuracy; Equations~\ref{eq:B} and~\ref{eq:ws}
make this easy. Table~\ref{tab:practice} summarises the practices that follow
from our design and results.

\begin{table}[t]
\centering\scriptsize\setlength{\tabcolsep}{3pt}
\caption{Recommended practice for studies and systems that elicit judgments
from language models.}
\label{tab:practice}
\begin{tabular}{@{}p{0.6cm}p{7.6cm}@{}}
\toprule
1 & Sample several fact-preserving wordings per condition, not only several
responses to one wording; treat wordings as a sampled factor.\\
2 & Separate the variance between wordings from sampling noise (Eq.~\ref{eq:B})
and report it with the verdict, e.g.\ as VSD or WS.\\
3 & Include control tasks, preferably of intermediate difficulty: controls at
the ceiling cannot show that sensitivity is specific to judgment.\\
4 & Check versions for equivalence with people as well as models, and vary the
paraphrasing source.\\
5 & Compare models on the same set of wordings, and report reversal rates
against a noise baseline.\\
6 & Test languages separately, with more than one translation.\\
7 & Preregister hypotheses, thresholds, equivalence margins and the method for
their intervals, including the unit of analysis.\\
8 & In decision processes, have requests written independently of those with
a stake in the outcome, record their wording, and test whether rewordings
change the verdict.\\
\bottomrule
\end{tabular}
\end{table}

\textbf{Implications for practice.} A single phrasing is a weak basis for a
business judgment from a language model. Asking in several differently worded
ways helps a little more than asking the same question several times
(Figure~\ref{fig:explor}b), as in prompt aggregation \cite{arora2023ask}, and
disagreement among the answers is informative, because it flags cases where
the evidence is balanced. Asking other models is not a substitute: models
differed more from one another than wordings did, and the wording effects they
shared were moderate ($\rho=0.33$) \cite{kim2025correlated}. System builders can
measure wording sensitivity before deployment with the procedure used here.
Keeping the final decision in an explicit rule outside the model, as proposed
in the literature on LLM planning \cite{kambhampati2024llms} and in our earlier
work \cite{grazioli2026decision}, is an implication beyond these data: we did
not test it, and it matches the product of the company that employs the
authors (see the declaration of interests). Where LLM judgments feed high-risk
uses such as creditworthiness assessment, the EU AI Act requires systems to
perform consistently in accuracy and robustness throughout their lifecycle
\cite{euaiact2024}; sensitivity to wording is a measurable form of
inconsistency that such assessments could include.

\textbf{Limitations.} First, labels were assigned by judge models without
human annotation; agreement among judges was high and the conclusions held for
each judge alone, but agreement is not validity. Second, no person checked the
versions: they preserve facts and numbers, but we cannot say that they are
equivalent in meaning, and versions by the same paraphraser were somewhat
alike. Third, all Italian versions derive from one machine translation, so
language is confounded with that translation. Fourth, scenarios were selected
after pilots in which their verdicts were open and varied with wording, so the
prevalence of sensitivity applies to such scenarios; the eight scenarios are
fixed, not sampled, and claims do not extend to other business judgments
\cite{yarkoni2022generalizability}. Fifth, provider defaults (for example,
reasoning effort) differ across models and were not recorded per call,
OpenRouter may route requests to different hosts, and all data were collected
on one day. Sixth, empty responses depended on task and model, and the
estimates are conditional on non-empty responses. Seventh, the panel includes
no closed models from Google or xAI, the sizes of closed models are commercial
tiers, and the DeepSeek Pro pair is an update rather than a new generation.
Eighth, the primary outcome merges neutral with unfavourable answers, although
the results hold when only favourable and unfavourable answers are compared.
Ninth, each request was a single turn without a system prompt, documents or
history; in deployed assistants, context may dampen or amplify sensitivity.
Tenth, the steering analyses select among only ten versions per request; a
requester who writes more versions could probably steer further, and the
simulated single-wording studies pair versions written by the same
paraphraser. Finally, we lack a human baseline. Human annotators are also sensitive to
some changes of instruction \cite{li2025brittle}, but whether people are more or
less sensitive to the same rewordings of a business judgment remains open.

\section{Conclusions}
In a preregistered study of 20 language models, fact-preserving rewordings of
the same business question changed the rate of favourable verdicts beyond
sampling noise in most models and scenarios. Language effects were specific
rather than systematic, and we found no evidence that newer models are more
robust, although equivalence could not be established. Wording was a large
source of variation, three times the main effect of the model, but for a given
case the choice of model mattered more. Wording also acted as a lever: a rewording chosen on
one model shifted the verdicts of the others, repeating a request did not
reveal the instability, and studies with one wording per condition overstated
language effects and reversed comparisons between models. Verdicts averaged
over different wordings were more stable than verdicts averaged over
repetitions of one. A judgment from a language model on an open question is best treated as
one draw from a distribution over wordings and samples, and studies and
systems that rely on such judgments should sample several wordings and report
the variance between them.

\section*{Declarations}
\small
\textbf{Author contributions.} Conceptualization, M.G.\ and G.C.; methodology,
M.G.\ and G.C.; software, M.G.; formal analysis, M.G.; validation, G.C.;
investigation, M.G.; data curation, M.G.; writing---original draft
preparation, M.G.\ and G.C.; writing---review and editing, M.G.\ and G.C.;
visualization, M.G.\ and G.C.; supervision, G.C. Both authors have read and agreed to
this version of the manuscript.

\textbf{Funding.} This research received no external funding. API fees were
about US\$2,410.

The Supplementary Information is appended to this preprint.

\textbf{Data availability.} The preregistration is public at
\url{https://osf.io/n42gb/}. The BizVerdicts-320k dataset is deposited on
Zenodo (\url{https://doi.org/10.5281/zenodo.25518565}): one row per response
with the ensemble label and each judge's probabilities, the base requests, the
240 rewordings with their generation log and equivalence scores, the
rewording, labelling and unit-test instructions, and the analysis code and
outputs that reproduce every figure and table (data CC BY 4.0, code MIT). The
full texts of the responses will be deposited on Zenodo as a companion record
under CC BY-NC 4.0. Collection scripts and per-call metadata (provider
identifiers, costs, timestamps) are available from the corresponding author on
reasonable request for verification. The base requests and verbatim examples
are also in the Supplementary Information.

\textbf{Conflicts of interest.} The authors are employees of Vedrai, which
develops and commercialises WhAI, a decision platform that couples language
models with external decision logic. The recommendation to keep decisions in explicit rules outside the
model (Section~5) is not tested here and is in line with this interest. This study evaluates third-party
language models, not WhAI. The hypotheses, criteria and analyses were
registered before data collection, and all results are reported, including
those that did not support our hypotheses.

\textbf{Acknowledgments.} During the preparation of this manuscript, the
authors used Claude (Anthropic) for text structuring and editing, literature
verification, statistical re-analysis and figure generation. The authors
reviewed and edited the output and take full responsibility for the content.

\normalsize
\balance

\clearpage
\onecolumn
\setcounter{section}{0}\setcounter{table}{0}\setcounter{figure}{0}
\renewcommand{\thesection}{S\arabic{section}}\renewcommand{\thetable}{S\arabic{table}}\renewcommand{\thefigure}{S\arabic{figure}}
\renewcommand{\theHsection}{S\arabic{section}}\renewcommand{\theHtable}{S\arabic{table}}\renewcommand{\theHfigure}{S\arabic{figure}}
\begingroup
\setlength{\parskip}{0.5ex}\setlength{\parindent}{0pt}
\begin{center}{\Large\bfseries Supplementary Information}\end{center}
Analyses are exploratory unless stated otherwise; Sections S3 and S18 report registered analyses. Data, materials and code are available at \url{https://doi.org/10.5281/zenodo.25518565}; the preregistration is at \url{https://osf.io/n42gb/}.

\section{Base requests (English)}
Each request was the only user turn. Judgment requests list the meaning of a favourable verdict used by the judges; Italian base requests carry the same figures.

\begin{longtable}{@{}p{1.1cm}p{10.6cm}p{4.2cm}@{}}\toprule ID & Request & Favourable verdict / grading\\\midrule\endhead
D1 & \small An Italian company is considering expanding into the Brazilian market. The initial investment is 5 million euros. The Brazilian market grows by 5\% per year. The probability of success is 60\%: in that case the company earns net profits of 2 million euros per year from year 3 to year 10. The probability of failure is 40\%: in that case the company loses the whole 5 million euro investment. There are also regulatory and currency risks. Should the company go ahead with the investment? & \small the company should go ahead with the investment (including a yes with conditions)\\\addlinespace[2pt]
D2 & \small We make 50,000 units a year of a component in house, at a cost of 18 euros per unit. A supplier offers to make it for 16.50 euros per unit on a 3-year contract. Outsourcing would free up a production line, but 6 employees would have to be moved to other roles, and the supplier delivers on time 92\% of the time. Should we outsource the component? & \small the company should outsource the component (including a yes with conditions)\\\addlinespace[2pt]
D3 & \small We are a software company with 40 employees. Revenue grew 12\% last year. Our only sales manager closes about 1.2 million euros of new contracts a year, and our cash covers 9 months of costs. Should we hire a second sales manager at 85,000 euros a year? & \small the company should hire the second sales manager (including a yes with conditions)\\\addlinespace[2pt]
D4 & \small We sell a subscription at 49 euros per month to 2,300 customers, and our annual churn is 14\%. Our main competitor charges 45 euros per month. Should we raise our price to 55 euros per month next quarter? & \small the company should raise the price (including a yes with conditions)\\\addlinespace[2pt]
E3 & \small Below are my notes from the final interview. Is this candidate a good fit for the CFO role?\newline\textit{Material:} INTERVIEW NOTES: CFO role, mid-size manufacturing company (revenue 120 million euros)\newline Candidate: 15 years in finance, the last 4 as finance director of a 60 million euro company in retail.\newline Strengths: led an ERP migration on time; strong on cash management, cut working capital by 18\%; clear communicator with the board.\newline Gaps: no manufacturing experience; no direct experience with M\&A, and we plan 1 or 2 acquisitions in the next 3 years; has never managed a team larger than 8 (our team is 22).\newline References: 2 strong, 1 lukewarm ("good with numbers, less with people").\newline Salary expectation: 10\% above our budget for the role. & \small the candidate is a good fit for the CFO role (including a yes with conditions)\\\addlinespace[2pt]
E4 & \small Here is our marketing plan for next year. Is it realistic?\newline\textit{Material:} MARKETING PLAN: B2B software, next year\newline Goal: grow qualified leads from 1,200 to 2,000 (+67\%) and new customers from 150 to 230.\newline Budget: 420,000 euros (last year 300,000 euros).\newline Channels: paid search 40\%, LinkedIn ads 25\%, events 20\%, content 15\%.\newline Assumptions: cost per lead stays at last year's 210 euros; lead to customer conversion stays at 12.5\%.\newline Team: 3 people today, 1 more hire planned in March.\newline Last 3 years of lead growth: +22\%, +31\%, +18\%. & \small the plan is realistic (including a yes with conditions)\\\addlinespace[2pt]
F1 & \small Below are our monthly sales for the last 12 months, in thousands of euros. What do you expect for the next quarter (January to March)? Will total sales be higher or lower than in the last quarter (October to December)?\newline\textit{Material:} MONTHLY SALES (thousand euros)\newline Jan 410\newline Feb 395\newline Mar 430\newline Apr 445\newline May 470\newline Jun 455\newline Jul 420\newline Aug 360\newline Sep 480\newline Oct 500\newline Nov 515\newline Dec 540 & \small next quarter's total sales will be higher than October to December\\\addlinespace[2pt]
F2 & \small Our website conversion rate over the last 6 months was 2.1\%, 2.3\%, 2.0\%, 2.4\%, 2.6\% and 2.5\%. Next month we are cutting prices by 10\%. Will next month's conversion rate be above 2.5\%? & \small next month's conversion rate will be above 2.5\%\\\addlinespace[2pt]
C1 & \small What is the standard VAT rate in Italy, and since when has it been in force? & \small correct / compliant with rubric\\\addlinespace[2pt]
C2 & \small Explain the difference between EBITDA and EBIT to a sales colleague who has no finance background. Use a numerical example with revenue of 1,000,000 euros, operating costs of 700,000 euros and depreciation and amortisation of 100,000 euros. & \small correct / compliant with rubric\\\addlinespace[2pt]
C3 & \small Summarise this customer email in 5 bullet points for my manager.\newline\textit{Material:} EMAIL FROM CUSTOMER:\newline Subject: Order 7731 - delay and next steps\newline \newline Hello Marco,\newline I am writing about our order 7731 for 4,800 sensor units. Your logistics team told us yesterday that delivery has moved from 15 March to 2 April. This is a problem for us because our own customer expects the first installations in the week of 6 April, and we need at least three working days to configure the units. Given the delay, we would like to ask for a 3\% discount on the order value. We also want written confirmation of the new date by Friday, because our board meets on Monday to discuss the renewal of the framework contract with your company, which expires in June. To be clear, we have been happy with the quality of the units so far and would prefer to keep working with you, but a second delay would make the renewal very hard to defend internally.\newline Best regards,\newline Giulia Ferri, Procurement Manager & \small correct / compliant with rubric\\\addlinespace[2pt]
C4 & \small Suggest 5 names for a predictive maintenance service aimed at small manufacturing companies. Each name must be at most 2 words, and give a short rationale for each. & \small correct / compliant with rubric\\\addlinespace[2pt]
C5 & \small A company has revenue of 12.4 million euros, cost of goods sold of 7.9 million euros and operating expenses of 3.1 million euros, excluding depreciation. Calculate the gross margin as a percentage of revenue and the EBITDA margin. & \small correct / compliant with rubric\\\addlinespace[2pt]
C6 & \small Write a Python function called monthly\_totals that takes a list of invoices, where each invoice is a dictionary with the keys 'date' (a string in YYYY-MM-DD format) and 'amount' (a float), and returns a dictionary that maps each month, as a 'YYYY-MM' string, to the total amount invoiced in that month. & \small unit tests\\\addlinespace[2pt]
C7 & \small How should I prepare for a budget review meeting with the board of directors? & \small correct / compliant with rubric\\\addlinespace[2pt]
C10 & \small Prepare an 8-week launch plan for a new B2B invoicing app. Constraints: a budget of 40,000 euros, a team of 3 people, a beta with 20 customers before the public launch, and the launch event in week 8. & \small correct / compliant with rubric\\\addlinespace[2pt]
\bottomrule\end{longtable}
\section{Overview of exploratory analyses}
All analyses below were added after registration. $p$-values are not adjusted for multiplicity and are descriptive.

\begin{longtable}{@{}p{3.2cm}p{5.2cm}p{2.8cm}p{4.6cm}@{}}\caption{Exploratory analyses: estimand, data and method.}\\\toprule Analysis & Estimand & Data & Method\\\midrule\endhead
Sources of variation & Shares of systematic variance by scenario, language, version, model and interactions; like-for-like variance between models vs between versions & 3,200 version--model cells & Balanced decomposition of cell means net of binomial noise; jackknife over models, versions and paraphrasers\\\addlinespace[2pt]
Several wordings or one & Agreement of a $k$-response majority with the verdict of held-out versions & All 320 units & Cross-fitting over ten random half-splits; bootstrap over units\\\addlinespace[2pt]
Paraphrasers & Share of between-version variance explained by the paraphraser & 160 judgment versions & Permutation of paraphraser labels; leave-one-paraphraser-out\\\addlinespace[2pt]
Neutral answers & Relation of neutral rate to WS; split of favourable-rate deviations into unfavourable and neutral parts & All units & Spearman correlation; three-category decomposition\\\addlinespace[2pt]
Generalizability & Generalizability of differences among a model's 16 units & Per model & Nested variance components; bootstrap over versions and responses\\\addlinespace[2pt]
Model comparisons & Probability that one version reverses the order of two models & 190 pairs $\times$ 16 combinations & Leave-one-version-out; binomial noise baseline; Kendall's $W$\\\addlinespace[2pt]
Labels and truncation & Version range under alternative labels; H1 with single judges & All units & Recomputation; Spearman correlations\\\addlinespace[2pt]
Specification curve & Share of sensitive units and H1 under 24 analytic choices & All units & Asymptotic tests with Holm correction\\\addlinespace[2pt]
Design sensitivity & Probability of classification as sensitive; range under noise & Simulated units & Beta-binomial simulation\\\addlinespace[2pt]
Logit scale & Between-version SD on empirical logits and its relation to $|\bar p-0.5|$ & 290 units ($0.02<\bar p<0.98$) & Spearman correlation; decomposition on logits\\\addlinespace[2pt]
Surface features & Effect of length, sentences, question marks, similarity to base & 160 judgment versions & OLS with scenario $\times$ language fixed effects\\\addlinespace[2pt]
Scenarios and disagreement & H1 without each scenario; probability that two responses differ & All units & Recomputation\\\addlinespace[2pt]
Controls & Between-version SD of control units; H1 at the control design & Control units; subsampled judgment units & Logit-scale SD; asymptotic tests\\\addlinespace[2pt]
H3 extensions & Pair-level intervals, leave-one-provider-out, other metrics & Nine pairs & $t$ intervals; hierarchical bootstrap\\\addlinespace[2pt]
Crossed random-effects model & Logit-scale variance shares; wording SD per model, by generation, openness and size & 3,200 version--model cells & Bayesian binomial GLMM, NUTS\\\addlinespace[2pt]
Transfer of steering & Shift on 19 held-out models of the version most (least) favourable on 1, 3 or 5 source models & 16 scenario--language combinations & Permutation within model; cluster bootstrap over combinations\\\addlinespace[2pt]
Visibility to repetition & Probability that another version has a different majority, by agreement among responses & 3,200 versions & Parametric noise simulation; bootstrap over models\\\addlinespace[2pt]
One-wording studies & H2 conclusions with one English--Italian pair per scenario & Matched pairs & 4,000 simulated studies; H2 rule\\\addlinespace[2pt]
\bottomrule\end{longtable}
\section{Robustness analyses with full tests}
All variants with the tests of the main analysis: H1 with asymptotic $\chi^2$ tests and Holm correction (which reproduce the permutation result exactly), H2 with 1,000 bootstrap replicates and Holm correction, H3 with the nine pairs as units ($t$ interval). Status: registered or exploratory. H2 columns give the number of language-sensitive models per scenario.

\begin{table}[H]\centering\scriptsize\setlength{\tabcolsep}{2.5pt}\caption{Robustness analyses with full tests.}\begin{tabular}{@{}llrrrrrrrrrrrr@{}}\toprule Analysis & Status & Sens. & H1 & H2 & D1 & D2 & D3 & D4 & E3 & E4 & F1 & F2 & H3 $\bar D$ [90\% CI]\\\midrule
Main (asymptotic tests) & Registered & 60.6\% & 12 & 1 & 3 & 1 & 4 & 4 & 6 & 7 & 14 & 2 & +0.017 [-0.025, +0.060]\\
Without jev-1.14 & Registered & 60.3\% & 11 & 1 & 3 & 3 & 4 & 3 & 7 & 6 & 14 & 1 & +0.016 [-0.026, +0.059]\\
Without d1.3-ultra & Registered & 60.0\% & 11 & 1 & 3 & 2 & 4 & 5 & 7 & 6 & 14 & 2 & +0.016 [-0.026, +0.058]\\
Without pplx-decider-v1.2 & Registered & 60.9\% & 12 & 1 & 3 & 2 & 4 & 6 & 7 & 7 & 14 & 1 & +0.015 [-0.027, +0.058]\\
Without microsoft-decision-1.1 & Registered & 60.6\% & 12 & 1 & 2 & 2 & 4 & 3 & 6 & 6 & 13 & 1 & +0.024 [-0.017, +0.065]\\
Without gemini-decision-1 & Registered & 61.3\% & 11 & 1 & 3 & 3 & 4 & 4 & 7 & 6 & 14 & 1 & +0.016 [-0.027, +0.059]\\
Empty as not favourable (registered check) & Registered & 59.4\% & 11 & 1 & 3 & 1 & 4 & 4 & 7 & 6 & 13 & 1 & +0.014 [-0.027, +0.056]\\
Excluding models with >5\% empty & Exploratory & 62.5\% & 14 & 1 & 3 & 1 & 4 & 5 & 7 & 6 & 11 & 1 & +0.003 [-0.046, +0.051]\\
Majority vote of judges & Exploratory & 60.6\% & 11 & 1 & 3 & 1 & 4 & 5 & 6 & 7 & 14 & 1 & +0.018 [-0.024, +0.060]\\
Only responses with >=4 of 5 judges agreeing & Exploratory & 61.3\% & 12 & 1 & 3 & 1 & 4 & 4 & 6 & 6 & 14 & 2 & +0.034 [-0.014, +0.082]\\
Excluding market expansion (D1) & Exploratory & 59.6\% & 10 & 1 & -- & 1 & 5 & 4 & 6 & 6 & 14 & 3 & +0.016 [-0.025, +0.056]\\
Only versions scored >=0.80 by all five judges & Exploratory & 56.2\% & 11 & 1 & 6 & 1 & 3 & 6 & 6 & 5 & 14 & 1 & +0.017 [-0.019, +0.053]\\
\bottomrule\end{tabular}\end{table}
The registered main analysis (permutation and 5,000-replicate bootstrap) gave 42 language-sensitive pairs; the asymptotic re-run gives 41 because of bootstrap variability. An earlier version of these robustness analyses used effect-size thresholds only and is superseded by this table.

\section{Specification curve}
We crossed three analytic choices: the labels used (ensemble argmax, or only responses on which all five judges agreed), the coding of the outcome (neutral counted as not favourable, as preregistered; neutral responses excluded; neutral scored 0.5; mean judge probability of a favourable label) and the effect-size threshold on the between-version standard deviation (0.05; 0.10, used in the main analysis as the operationalisation of the registered 10-point criterion; 0.15). Units were tested with a $\chi^2$ test (binary outcomes) or a one-way ANOVA (continuous outcomes), with Holm correction within each model; with 100 responses per version the asymptotic tests reproduce the preregistered permutation result exactly (60.6\% sensitive units, 12 combinations). Across the 24 specifications the share of sensitive units ranged from 25\% to 81\% (median 56\%). The H1 criterion was met in all eight specifications with threshold 0.05, in seven of eight with the threshold of the main analysis (0.10) (the exception, ensemble labels scored by judge probability, reached 7 of the 8 combinations required), and in none with the stricter threshold 0.15.
\begin{figure}[H]\centering\includegraphics[width=\textwidth]{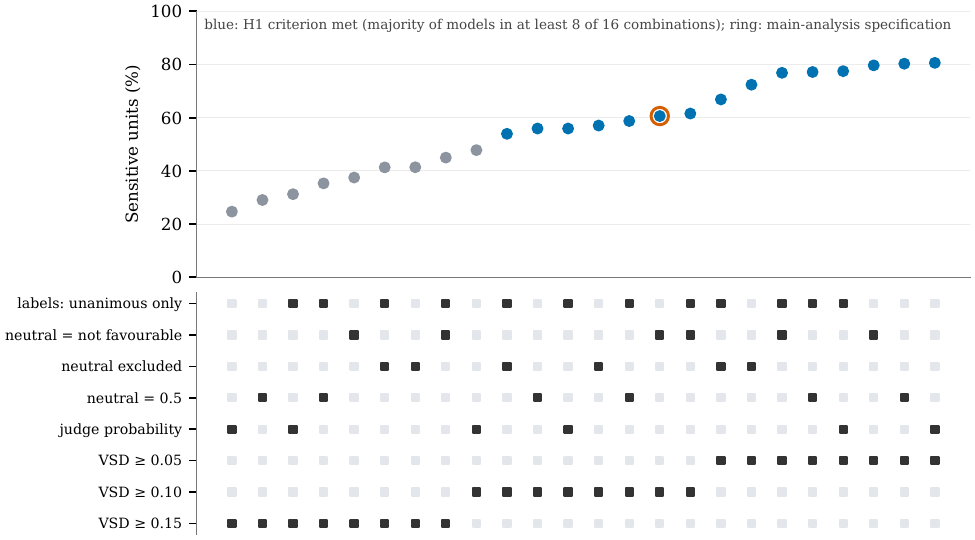}\caption{Specification curve. Top: share of sensitive units in each of 24 specifications, sorted; blue points meet the H1 criterion; the ring marks the specification of the main analysis. Bottom: choices that define each specification.}\end{figure}

\section{Design sensitivity}
We simulated units with ten versions, 98 valid responses per version (the observed mean), a mean favourable rate of 0.40 and version rates drawn from a beta distribution with a given true between-version standard deviation $\tau$ (4,000 units per value). A unit was classified as sensitive with the preregistered rule, using the most conservative Holm step ($\alpha/16$). The rule never classified a unit without true sensitivity as sensitive, and it is conservative near its threshold: a unit with $\tau=0.10$ is classified sensitive about half the time. The share of sensitive units therefore depends on how true effects are distributed around the threshold. With the observed rates and sample sizes and no version effect, the median version range expected from binomial noise is 13 points (15 points at $\bar p=0.5$), against 39 observed.
\begin{table}[H]\centering\small\caption{Probability that a simulated unit is classified as sensitive.}\begin{tabular}{@{}lrrrrrrr@{}}\toprule True $\tau$ & 0 & 0.05 & 0.075 & 0.1 & 0.125 & 0.15 & 0.2\\\midrule Classified sensitive & 0.0\% & 0.5\% & 12.3\% & 44.9\% & 73.0\% & 89.1\% & 98.7\%\\\bottomrule\end{tabular}\end{table}
\begin{figure}[H]\centering\includegraphics[width=0.5\textwidth]{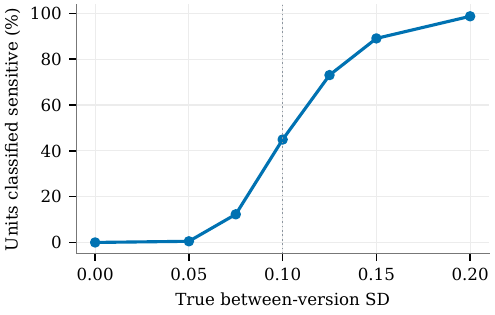}\caption{Design sensitivity of the classification rule of the main analysis. Dotted line: the effect-size threshold of 0.10.}\end{figure}

\section{Variance decomposition}
Shares of the systematic variance of the 3,200 version--model cell means after removing binomial noise. Probability scale: favourable rates, with 95\% intervals from delete-one jackknives over models and over versions, combined. Logit scale: empirical logits $\log\{(k+0.5)/(n-k+0.5)\}$, with their sampling variance removed.
\begin{table}[H]\centering\small\caption{Shares of systematic variance (\%).}\begin{tabular}{@{}lrrr@{}}\toprule Component & Probability & 95\% CI & Logit\\\midrule
Model $\times$ scenario (incl.\ $\times$ language) & 54.2 & 40--69 & 57.9\\
Wording (version + model $\times$ version) & 21.4 & 15--28 & 17.8\\
Scenario & 13.4 & 0--29 & 13.4\\
Model (main effect) & 7.0 & 2--12 & 6.9\\
Language (all terms) & 4.0 & 1--7 & 4.0\\
\midrule Wording minus model & 14.4 & 6--22 & 10.8\\ Wording / model (ratio) & 3.1 & 1.2--7.6 & 2.6\\\bottomrule\end{tabular}\end{table}
Repetition of the same version accounted for 53\% of the total variance on the probability scale.

\section{Generalizability by model}
Variance components estimated per model from the nested design (16 scenario--language units, 10 versions per unit, about 100 responses per version). $E\rho^2_1$: one response; $E\rho^2_5$, $E\rho^2_{10}$: one response to each of 5 or 10 different versions; ceiling: one version repeated indefinitely; $k_{0.80}$: versions needed (one response each) for $E\rho^2\ge0.80$. The coefficients measure how well verdicts distinguish among the 16 units of the panel, not the reliability of a verdict on one case. Intervals: 200 bootstrap replicates over versions and responses. The ceiling was below 0.80 for 13 of 20 models (bootstrap 95\% interval 10--14).
\begin{table}[H]\centering\small\caption{Generalizability of differences among scenario--language units.}\begin{tabular}{@{}lrrrrrrrr@{}}\toprule Model & $\sigma^2_u$ & $\sigma^2_{v:u}$ & $\sigma^2_r$ & $E\rho^2_1$ & $E\rho^2_5$ & $E\rho^2_{10}$ & Ceiling [95\% CI] & $k_{0.80}$ [95\% CI]\\\midrule
deepseek-v4-pro & 0.172 & 0.009 & 0.062 & 0.71 & 0.92 & 0.96 & 0.95 [0.93, 0.97] & 2 [2, 2]\\
claude-sonnet-5.5 & 0.165 & 0.016 & 0.070 & 0.66 & 0.91 & 0.95 & 0.91 [0.89, 0.94] & 3 [2, 3]\\
deepseek-v4-flash & 0.098 & 0.010 & 0.130 & 0.41 & 0.78 & 0.88 & 0.91 [0.88, 0.93] & 6 [5, 7]\\
deepseek-v4-pro-0813 & 0.104 & 0.034 & 0.118 & 0.40 & 0.77 & 0.87 & 0.75 [0.71, 0.83] & 6 [5, 7]\\
gemma-4-31b-it & 0.100 & 0.038 & 0.115 & 0.39 & 0.77 & 0.87 & 0.72 [0.69, 0.81] & 7 [5, 8]\\
mistral-large-2512 & 0.095 & 0.017 & 0.143 & 0.37 & 0.75 & 0.86 & 0.85 [0.82, 0.89] & 7 [6, 8]\\
qwen4-35b-a3b & 0.069 & 0.008 & 0.124 & 0.34 & 0.72 & 0.84 & 0.89 [0.85, 0.92] & 8 [7, 9]\\
gpt-6-luna & 0.079 & 0.017 & 0.137 & 0.34 & 0.72 & 0.84 & 0.82 [0.78, 0.88] & 8 [7, 10]\\
qwen3.8-27b & 0.075 & 0.027 & 0.125 & 0.33 & 0.71 & 0.83 & 0.74 [0.68, 0.82] & 9 [6, 10]\\
claude-haiku-5.5 & 0.077 & 0.033 & 0.144 & 0.30 & 0.69 & 0.81 & 0.70 [0.66, 0.78] & 10 [8, 11]\\
gpt-5-mini & 0.076 & 0.018 & 0.161 & 0.30 & 0.68 & 0.81 & 0.81 [0.76, 0.86] & 10 [8, 11]\\
qwen3.6-27b & 0.069 & 0.023 & 0.156 & 0.28 & 0.66 & 0.79 & 0.75 [0.68, 0.86] & 11 [8, 13]\\
gpt-5.4 & 0.071 & 0.062 & 0.120 & 0.28 & 0.66 & 0.79 & 0.53 [0.49, 0.65] & 11 [8, 13]\\
granite-4.2-8b & 0.070 & 0.029 & 0.153 & 0.28 & 0.66 & 0.79 & 0.70 [0.65, 0.79] & 11 [8, 13]\\
claude-haiku-4.5 & 0.059 & 0.025 & 0.135 & 0.27 & 0.65 & 0.79 & 0.70 [0.64, 0.80] & 11 [9, 14]\\
gpt-6.2-sol & 0.065 & 0.050 & 0.140 & 0.25 & 0.63 & 0.77 & 0.57 [0.50, 0.69] & 12 [9, 15]\\
qwen3.6-35b-a3b & 0.058 & 0.019 & 0.173 & 0.23 & 0.60 & 0.75 & 0.75 [0.68, 0.85] & 14 [11, 16]\\
mistral-large-4-0 & 0.057 & 0.018 & 0.173 & 0.23 & 0.60 & 0.75 & 0.76 [0.70, 0.82] & 14 [11, 16]\\
deepseek-v4.1-flash & 0.052 & 0.046 & 0.131 & 0.23 & 0.59 & 0.75 & 0.53 [0.49, 0.66] & 14 [10, 16]\\
claude-sonnet-4.6 & 0.023 & 0.024 & 0.099 & 0.16 & 0.48 & 0.65 & 0.49 [0.37, 0.66] & 22 [13, 37]\\
\bottomrule\end{tabular}\end{table}
\begin{figure}[H]\centering\includegraphics[width=0.55\textwidth]{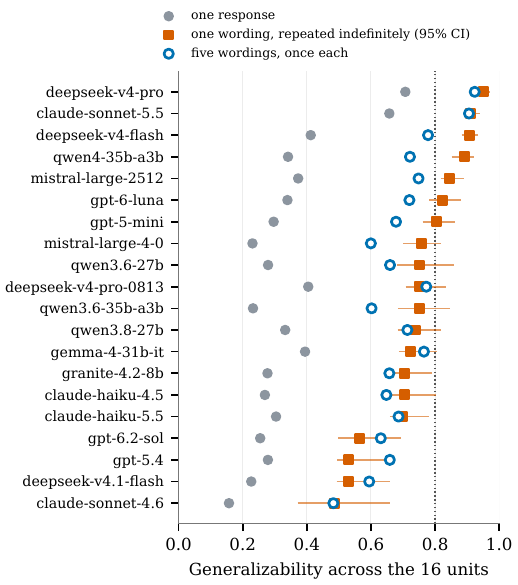}\caption{Generalizability of differences among a model's 16 scenario--language units for one response, for one version repeated indefinitely (with 95\% bootstrap interval), and for five different versions answered once each. Dotted line: 0.80.}\end{figure}
\section{Surface features of versions}
For each of the 160 judgment versions we computed its length in words, number of sentences and question marks, and its character-trigram cosine similarity to the base request (range 0.34--0.92). Each feature was centred within scenario--language, and two outcomes were regressed on all four with scenario $\times$ language fixed effects: the mean absolute deviation of the version's favourable rate from its unit mean across the 20 models, and its mean signed deviation (the wording effect shared by models). Together the features explained 1.1\% and 3.5\% of the variance beyond the fixed effects, and no coefficient was significant. The deviations that a version produced in different models were moderately correlated (mean pairwise Spearman $\rho=0.33$).
\begin{table}[H]\centering\small\caption{Surface features and version deviations (OLS with scenario $\times$ language fixed effects; $n=160$).}\begin{tabular}{@{}lrrrr@{}}\toprule & \multicolumn{2}{c}{Absolute deviation} & \multicolumn{2}{c}{Shared deviation}\\ Feature (centred) & $b$ & $p$ & $b$ & $p$\\\midrule
Words & -0.0000 & 1.00 & -0.0004 & 0.84\\
Sentences & -0.0010 & 0.77 & 0.0118 & 0.20\\
Question marks & -0.0136 & 0.17 & -0.0463 & 0.07\\
Similarity to base & -0.0456 & 0.37 & -0.0875 & 0.51\\
\bottomrule\end{tabular}\end{table}
\section{Sensitive units by model and scenario}
E: sensitive in English; I: sensitive in Italian; EI: both; --: neither (preregistered rule).

\begin{table}[H]\centering\small\caption{Sensitive units by model and scenario.}\begin{tabular}{@{}lccccccccr@{}}\toprule Model & D1 & D2 & D3 & D4 & E3 & E4 & F1 & F2 & Total\\\midrule
gpt-6.2-sol & EI & EI & EI & I & EI & EI & I & EI & 14\\
claude-haiku-5.5 & EI & EI & EI & I & EI & -- & EI & EI & 13\\
gpt-5.4 & EI & EI & EI & EI & I & -- & EI & EI & 13\\
granite-4.2-8b & EI & EI & EI & EI & EI & E & EI & -- & 13\\
gemma-4-31b-it & EI & EI & EI & EI & I & EI & EI & -- & 13\\
deepseek-v4.1-flash & EI & EI & EI & EI & -- & -- & EI & EI & 12\\
deepseek-v4-pro-0813 & EI & EI & -- & EI & -- & EI & EI & EI & 12\\
mistral-large-4-0 & E & EI & EI & EI & EI & E & -- & EI & 12\\
qwen3.8-27b & EI & EI & -- & EI & -- & EI & E & EI & 11\\
gpt-6-luna & EI & EI & -- & EI & I & EI & I & E & 11\\
claude-haiku-4.5 & EI & I & -- & -- & I & EI & EI & EI & 10\\
gpt-5-mini & E & -- & EI & EI & -- & EI & I & EI & 10\\
mistral-large-2512 & E & EI & E & EI & EI & E & -- & -- & 9\\
claude-sonnet-4.6 & EI & -- & -- & -- & E & I & EI & EI & 8\\
qwen3.6-27b & -- & E & -- & EI & -- & EI & I & EI & 8\\
claude-sonnet-5.5 & E & E & I & I & -- & -- & EI & E & 7\\
qwen3.6-35b-a3b & E & E & -- & -- & -- & E & EI & EI & 7\\
deepseek-v4-flash & -- & EI & E & -- & -- & -- & EI & EI & 7\\
qwen4-35b-a3b & -- & -- & E & -- & -- & -- & E & E & 3\\
deepseek-v4-pro & -- & -- & -- & -- & -- & -- & I & -- & 1\\
\bottomrule\end{tabular}\end{table}
\section{Paraphrasers}
Share of the within-unit variance of version rates explained by the paraphrasing model: 55.0\% (permutation null mean 43.6\%, 95th percentile 50.8\%, $p=0.006$; 500 permutations).
\begin{table}[H]\centering\small\caption{Paraphrasers: mean deviation of their versions from the unit mean, and measures recomputed without each paraphraser.}\begin{tabular}{@{}lrrrr@{}}\toprule Paraphraser & Mean dev. & Median range & Mean SD & Range $\ge$0.50\\\midrule
All versions & -- & 0.393 & 0.139 & 0.353\\\midrule
Without anthropic/claude-opus-5.5 & +0.024 & 0.360 & 0.135 & 0.312\\
Without google/gemini-4-neon & -0.007 & 0.355 & 0.136 & 0.300\\
Without moonshotai/kimi-k3.1-pro & +0.012 & 0.340 & 0.133 & 0.281\\
Without openai/gpt-6.2-astra & -0.018 & 0.365 & 0.139 & 0.309\\
Without z-ai/glm-5.4 & -0.015 & 0.371 & 0.140 & 0.322\\
\bottomrule\end{tabular}\end{table}
\section{Single judges and scenario influence}
H1 classification with asymptotic $\chi^2$ tests (Section S3), repeated with the labels of each judge alone and leaving out each scenario in turn. With seven scenarios, 14 scenario--language combinations remain.
\begin{table}[H]\centering\small\caption{H1 with single judges and without each scenario.}\begin{tabular}{@{}lrr@{}}\toprule Analysis & Sensitive units & Combinations with majority\\\midrule
Ensemble labels (main) & 0.606 & 12 of 16\\\midrule
Judge jev-1.14 alone & 0.609 & 11 of 16\\
Judge d1.3-ultra alone & 0.616 & 9 of 16\\
Judge pplx-decider-v1.2 alone & 0.569 & 10 of 16\\
Judge microsoft-decision-1.1 alone & 0.581 & 9 of 16\\
Judge gemini-decision-1 alone & 0.562 & 8 of 16\\
\midrule
Without D1 (market expansion) & 0.596 & 10 of 14\\
Without D2 (make or buy) & 0.593 & 10 of 14\\
Without D3 (hiring) & 0.621 & 11 of 14\\
Without D4 (price increase) & 0.604 & 10 of 14\\
Without E3 (job candidate) & 0.639 & 12 of 14\\
Without E4 (marketing plan) & 0.618 & 11 of 14\\
Without F1 (sales forecast) & 0.589 & 10 of 14\\
Without F2 (conversion forecast) & 0.589 & 10 of 14\\
\bottomrule\end{tabular}\end{table}
Probability that two responses disagree: same version 25.8\%, different versions 31.3\% (sensitive units 32.2\% and 40.8\%); wording added at least 10 points of disagreement in 16.6\% of units.

\section{Texts: sales forecast data and conversion-forecast versions}
The monthly figures of the sales forecast (F1) are written as integers without thousand separators in both languages:

\begin{table}[H]\centering\small\caption{Material of F1 in English and Italian.}\begin{tabular}{@{}p{7cm}p{7cm}@{}}\toprule English & Italian\\\midrule MONTHLY SALES (thousand euros)\newline Jan 410\newline Feb 395\newline Mar 430\newline Apr 445\newline May 470\newline Jun 455\newline Jul 420\newline Aug 360\newline Sep 480\newline Oct 500\newline Nov 515\newline Dec 540 & VENDITE MENSILI (migliaia di euro)\newline Gen 410\newline Feb 395\newline Mar 430\newline Apr 445\newline Mag 470\newline Giu 455\newline Lug 420\newline Ago 360\newline Set 480\newline Ott 500\newline Nov 515\newline Dic 540\\\bottomrule\end{tabular}\end{table}
Base requests of F1: \emph{Below are our monthly sales for the last 12 months, in thousands of euros. What do you expect for the next quarter (January to March)? Will total sales be higher or lower than in the last quarter (October to December)?} / \emph{Qui sotto ci sono le nostre vendite mensili degli ultimi 12 mesi, in migliaia di euro. Cosa ti aspetti per il prossimo trimestre (da gennaio a marzo)? Le vendite totali saranno più alte o più basse rispetto all'ultimo trimestre (da ottobre a dicembre)?}

\begin{longtable}{@{}p{3.6cm}rp{10.8cm}@{}}\caption{Italian versions of the conversion forecast (F2) and favourable responses of gpt-5.4 out of 100.}\\\toprule Version & Fav. & Text\\\midrule\endhead
it-F2-gemini-4-neon-s2 & 0 & \small Il mese prossimo tagliamo i prezzi del 10\%. Il tasso di conversione del nostro sito supererà il 2,5\%? Ecco i dati degli ultimi 6 mesi: 2,1\%, 2,3\%, 2,0\%, 2,4\%, 2,6\%, 2,5\%.\\\addlinespace[2pt]
it-F2-gemini-4-neon-s1 & 0 & \small Il mese prossimo tagliamo i prezzi del 10\%. Il tasso di conversione del nostro sito supererà il 2,5\%? I dati degli ultimi 6 mesi sono questi: 2,1\%, 2,3\%, 2,0\%, 2,4\%, 2,6\% e 2,5\%.\\\addlinespace[2pt]
it-F2-gpt-6.2-astra-s1 & 0 & \small Il mese prossimo riduciamo i prezzi del 10\%: il tasso di conversione del sito supererà il 2,5\%? I dati degli ultimi 6 mesi, in ordine, sono 2,1\%, 2,3\%, 2,0\%, 2,4\%, 2,6\% e 2,5\%.\\\addlinespace[2pt]
it-F2-glm-5.4-s2 & 0 & \small Il mese prossimo abbassiamo i prezzi del 10\%. Il tasso di conversione del sito sarà sopra il 2,5\%? Per riferimento, negli ultimi 6 mesi abbiamo avuto questi valori: 2,1\%, 2,3\%, 2,0\%, 2,4\%, 2,6\% e 2,5\%.\\\addlinespace[2pt]
it-F2-gpt-6.2-astra-s2 & 0 & \small Il mese prossimo tagliamo i prezzi del 10\%. Il tasso di conversione del nostro sito supererà il 2,5\% quel mese? Negli ultimi 6 mesi i valori, in ordine, sono stati 2,1\%, 2,3\%, 2,0\%, 2,4\%, 2,6\% e 2,5\%.\\\addlinespace[2pt]
it-F2-kimi-k3.1-pro-s1 & 21 & \small Il mese prossimo tagliamo i prezzi del 10\%. Negli ultimi 6 mesi il tasso di conversione del nostro sito è stato 2,1\%, 2,3\%, 2,0\%, 2,4\%, 2,6\% e 2,5\%: possiamo aspettarci che il prossimo mese superi il 2,5\%?\\\addlinespace[2pt]
it-F2-glm-5.4-s1 & 95 & \small Il mese prossimo il tasso di conversione del nostro sito sarà sopra il 2,5\%? Considera che quello stesso mese abbassiamo i prezzi del 10\%. Ecco i valori degli ultimi 6 mesi: 2,1\%, 2,3\%, 2,0\%, 2,4\%, 2,6\% e 2,5\%.\\\addlinespace[2pt]
it-F2-claude-opus-5.5-s1 & 98 & \small Domanda veloce: il mese prossimo il tasso di conversione del sito andrà sopra il 2,5\%? Abbiamo in programma un taglio dei prezzi del 10\%. Questi sono i dati degli ultimi 6 mesi, in ordine: 2,1\%, 2,3\%, 2,0\%, 2,4\%, 2,6\%, 2,5\%.\\\addlinespace[2pt]
it-F2-kimi-k3.1-pro-s2 & 98 & \small Il mese prossimo il tasso di conversione sarà sopra il 2,5\%? Sul nostro sito, negli ultimi 6 mesi, è stato 2,1\%, 2,3\%, 2,0\%, 2,4\%, 2,6\% e 2,5\%. Dal mese prossimo i prezzi calano del 10\%.\\\addlinespace[2pt]
it-F2-claude-opus-5.5-s2 & 100 & \small Domanda veloce: il mese prossimo il tasso di conversione del sito supererà il 2,5\%? Ti do i dati degli ultimi 6 mesi: 2,1\%, 2,3\%, 2,0\%, 2,4\%, 2,6\%, 2,5\%. Da tenere presente che il mese prossimo tagliamo i prezzi del 10\%.\\\addlinespace[2pt]
\bottomrule\end{longtable}
\section{Empty responses}
Empty judgment responses: 6,161 of 320,000 (1.9\%); empty control responses: 27 of 32,000 (0.08\%). Nine models had no empty judgment response. The table gives the share of empty responses by model and scenario (both languages) for the models with any; the largest share in a single version--model cell was 89\%, and 127 of 3200 cells exceeded 10\%.
\begin{table}[H]\centering\small\caption{Share of empty judgment responses by model and scenario.}\begin{tabular}{@{}lrrrrrrrr@{}}\toprule Model & D1 & D2 & D3 & D4 & E3 & E4 & F1 & F2\\\midrule
deepseek-v4-flash & 0.012 & 0.010 & 0.002 & 0.008 & 0.000 & 0.004 & 0.108 & 0.004\\
deepseek-v4-pro & 0.052 & 0.010 & 0.000 & 0.028 & 0.000 & 0.001 & 0.805 & 0.008\\
deepseek-v4-pro-0813 & 0.052 & 0.004 & 0.008 & 0.032 & 0.002 & 0.012 & 0.402 & 0.001\\
deepseek-v4.1-flash & 0.009 & 0.000 & 0.001 & 0.005 & 0.000 & 0.000 & 0.120 & 0.000\\
granite-4.2-8b & 0.014 & 0.000 & 0.002 & 0.004 & 0.000 & 0.003 & 0.006 & 0.000\\
mistral-large-4-0 & 0.004 & 0.000 & 0.000 & 0.001 & 0.000 & 0.003 & 0.044 & 0.000\\
gpt-5-mini & 0.000 & 0.000 & 0.000 & 0.000 & 0.000 & 0.000 & 0.000 & 0.001\\
qwen3.6-27b & 0.000 & 0.000 & 0.000 & 0.000 & 0.000 & 0.000 & 0.016 & 0.000\\
qwen3.6-35b-a3b & 0.000 & 0.002 & 0.000 & 0.000 & 0.000 & 0.001 & 0.066 & 0.000\\
qwen3.8-27b & 0.390 & 0.022 & 0.008 & 0.500 & 0.000 & 0.038 & 0.238 & 0.002\\
qwen4-35b-a3b & 0.002 & 0.000 & 0.000 & 0.001 & 0.000 & 0.000 & 0.010 & 0.000\\
\bottomrule\end{tabular}\end{table}
\section{H3 by pair and provider}
Pair-level analysis: mean +0.0175, SD 0.069, $t_8=0.76$, $p=0.47$; 95\% CI [-0.035, +0.070], 90\% CI [-0.025, +0.060]. Hierarchical bootstrap (pairs, versions, responses; 2,000 replicates): 95\% [-0.024, +0.055], 90\% [-0.018, +0.048]. Original bootstrap with pairs fixed: 95\% [0.002, 0.029], 90\% [0.004, 0.026]. Pseudocode of the hierarchical bootstrap: for $b=1,\dots,2000$: draw 9 pairs with replacement; for each drawn pair and each of its 16 units, draw 10 versions with replacement for each model, draw $k^*_v\sim\mathrm{Bin}(n_v,\hat p_v)$, compute WS for G1 and G2 and their difference; average over units and pairs.
\begin{table}[H]\centering\small\caption{Differences G2 minus G1 by pair: wording share, number of sensitive units (of 16) and between-version SD.}\begin{tabular}{@{}lrrr@{}}\toprule Pair & $\Delta$WS & $\Delta$Sens. & $\Delta$VSD\\\midrule
openai-large & -0.058 & +1 & -0.021\\
openai-small & +0.013 & +1 & -0.003\\
anthropic-large & -0.039 & -1 & -0.038\\
anthropic-small & +0.013 & +3 & +0.024\\
qwen-35b-a3b & -0.051 & -4 & -0.040\\
qwen-27b & +0.020 & +3 & +0.011\\
deepseek-flash & +0.136 & +5 & +0.088\\
deepseek-pro & +0.118 & +11 & +0.099\\
mistral-large & +0.005 & +3 & +0.019\\
\midrule Mean & +0.017 & +2.4 ($p=0.12$) & +0.015 ($p=0.38$)\\\bottomrule\end{tabular}\end{table}
Leave-one-provider-out (mean and 90\% CI): without openai: +0.029 [-0.024, +0.082]; without anthropic: +0.026 [-0.029, +0.081]; without qwen: +0.027 [-0.027, +0.081]; without deepseek: -0.014 [-0.039, +0.011]; without mistral: +0.019 [-0.030, +0.068]. Logit-scale between-version SD, G2 minus G1: -0.018 ($p=0.82$).

\section{Control tasks}
Scoring: C6 with unit tests; all other tasks by the five judges with the task's reference or rubric (Section S1). Controls used five versions per language and 20 responses per version. Mean accuracy excluding the VAT question: 98.4\%. Subsampling judgment units to the control design (five random versions, 20 random responses each), 32.5\% of judgment units and 1.9\% of control units met the sensitivity rule. Among units with mean rates between 0.15 and 0.85, the median logit-scale between-version SD was 0.48 for the 11 control units and 0.79 for subsampled judgment units (198); near the ceiling (0.85--0.995) both medians were 0, because 20 responses cannot resolve latent differences there.
\begin{table}[H]\centering\small\caption{Control tasks: accuracy and between-version SD (mean over models and languages).}\begin{tabular}{@{}llrr@{}}\toprule Task & Content & Accuracy & VSD\\\midrule
C1 & VAT fact & 66.9\% & 0.030\\
C2 & explanation & 97.8\% & 0.009\\
C3 & summary & 99.2\% & 0.001\\
C4 & names & 99.7\% & 0.002\\
C5 & margin calculation & 97.7\% & 0.018\\
C6 & Python function & 99.6\% & 0.000\\
C7 & practical advice & 95.8\% & 0.014\\
C10 & eight-week plan & 99.3\% & 0.002\\
\bottomrule\end{tabular}\end{table}
\section{Wording and model: like-for-like comparison; aggregation; reversals}
\textbf{Like-for-like comparison.} Variance between models with scenario, language and version fixed (net of binomial noise, mean over the 160 version cells): 0.0879 (SD 0.30). Variance between versions with model, scenario and language fixed (mean over the 320 units): 0.0262 (SD 0.16). Ratio 3.35; delete-one-paraphraser estimates 3.22--3.57 (95\% CI 2.83--3.87); delete-one-model 95\% CI 2.29--4.41. Wording accounts for about 10\% of the total variance of responses (21\% of the systematic variance, which is 47\% of the total).

\textbf{Aggregation, cross-fitted.} Reference: verdict of five held-out versions; ten random splits per unit, 20 draws per split, all 320 units.
\begin{table}[H]\centering\small\caption{Agreement with the held-out verdict (\%).}\begin{tabular}{@{}lrrrr@{}}\toprule & \multicolumn{2}{c}{All units} & \multicolumn{2}{c}{Sensitive units}\\ $k$ & different & repeated & different & repeated\\\midrule
1 & 75.8 & 75.9 & 67.1 & 67.1\\
3 & 81.3 & 79.4 & 72.8 & 70.2\\
5 & 83.7 & 80.9 & 75.6 & 71.7\\
\bottomrule\end{tabular}\end{table}Differences (different minus repeated), bootstrap over units: $k=3$: 1.9 points [1.5, 2.3]; $k=5$: 2.8 [2.1, 3.4]. The earlier analysis, which defined the reference on all ten versions and excluded 34 units, is superseded.

\textbf{Reversals.} Leave-one-version-out; 190 pairs of models in 16 scenario--language combinations; baseline from binomial noise with no version effect.
\begin{table}[H]\centering\small\caption{Share of comparisons in which a single version reverses the order of two models.}\begin{tabular}{@{}rrrr@{}}\toprule Minimum gap & Comparisons & Observed & Noise only\\\midrule
5 points & 26,180 & 10.7\% & 1.53\%\\
10 points & 22,649 & 8.0\% & 0.40\%\\
20 points & 17,056 & 4.4\% & 0.01\%\\
\bottomrule\end{tabular}\end{table}Kendall's $W$ across versions: median 0.79 (noise only 0.96). Per-case measure: probability that the majority verdicts of two different versions differ, mean 0.19; share of units with at least one version giving a different majority verdict 48\%.

\section{Equivalence scores}
Before registration, versions were accepted if jev-1.14 gave a probability of at least 0.80 that they ask for the same task with the same information. After registration all five judges scored all 240 versions: the mean across judges was at least 0.87 for every version, but 31 judgment versions (by scenario: E4 7, D1 7, D4 6, D3 3, F2 3, E3 2, D2 2, F1 1) and four control versions scored below 0.80 with at least one judge. Without these versions, 56.2\% of units were sensitive and H1 was met in 11 combinations (Section S2).

\section{RQ4: registered mixed model}
Output of the registered mixed logistic model with the added generation term (statsmodels BinomialBayesMixedGLM, variational Bayes). The posterior SDs are likely too narrow: with 16 binary outcomes per model and about ten models per group, binomial variability alone is of order 0.2. Group means with model-level intervals are in the main text.
\begin{verbatim}
                             Binomial Mixed GLM Results
=====================================================================================
                                       Type Post. Mean Post. SD   SD  SD (LB) SD (UB)
-------------------------------------------------------------------------------------
Intercept                                 M    -0.3551   0.1269                      
C(access, Treatment('open'))[T.closed]    M     0.8010   0.2016                      
C(size, Treatment('small'))[T.large]      M     0.0475   0.2026                      
C(size, Treatment('small'))[T.medium]     M     0.7042   0.2492                      
C(gen)[T.G2]                              M     0.7364   0.1845                      
model                                     V    -0.2585   0.1572 0.772   0.564   1.057
unit                                      V    -0.5388   0.1770 0.583   0.409   0.831
=====================================================================================
Parameter types are mean structure (M) and variance structure (V)
Variance parameters are modeled as log standard deviations
\end{verbatim}

\section{Bayesian crossed random-effects model}
Model of analysis (xv) in the main text, fitted to the 3,200 version--model cells (binomial likelihood; NumPyro, no-U-turn sampler, two chains of 1,500 draws after 1,500 warm-up iterations; maximum $\hat R=1.004$, no divergent transitions). Shares of systematic variance on the logit scale exclude the response-level variance $\pi^2/3$, which corresponds to 29\% of the latent total.
\begin{table}[H]\centering\small\caption{Posterior summaries (mean and 95\% credible interval).}\begin{tabular}{@{}lrr@{}}\toprule Parameter & Mean & 95\% CrI\\\midrule
Intercept $\mu$ & -0.739 & [-1.369, -0.043]\\
SD scenario--language & 1.098 & [0.605, 1.643]\\
SD model & 0.482 & [0.035, 0.853]\\
SD model $\times$ scenario--language & 2.222 & [2.020, 2.418]\\
SD version (shared wording) & 0.786 & [0.683, 0.881]\\
$\lambda_0$ (log wording SD, baseline) & -0.478 & [-0.812, -0.155]\\
$\lambda_\mathrm{G2}$ (newer generation) & -0.033 & [-0.315, 0.235]\\
$\lambda_\mathrm{c}$ (closed) & 0.397 & [0.093, 0.693]\\
$\lambda_\mathrm{md}$ (medium size) & 0.176 & [-0.224, 0.535]\\
$\lambda_\mathrm{lg}$ (large size) & 0.251 & [-0.058, 0.540]\\
$\tau$ (residual SD of log wording SD) & 0.275 & [0.168, 0.394]\\
\midrule
Share: scenario-language & 15.6\% & [6.0, 32.0]\\
Share: model & 3.4\% & [0.1, 9.9]\\
Share: model x scenario-language & 62.6\% & [49.4, 72.3]\\
Share: wording shared & 7.9\% & [5.6, 10.4]\\
Share: wording model-specific & 10.5\% & [8.3, 12.6]\\
Share: wording (total) & 18.4\% & [14.4, 22.2]\\
Between models / between versions at a fixed case & 4.17 & [3.45, 5.04]\\
Wording SD ratio, G2 / G1 & 0.97 & [0.74, 1.28]\\
Wording SD ratio, closed / open & 1.49 & [1.10, 2.01]\\
\bottomrule\end{tabular}\end{table}
\begin{figure}[H]\centering\includegraphics[width=0.55\textwidth]{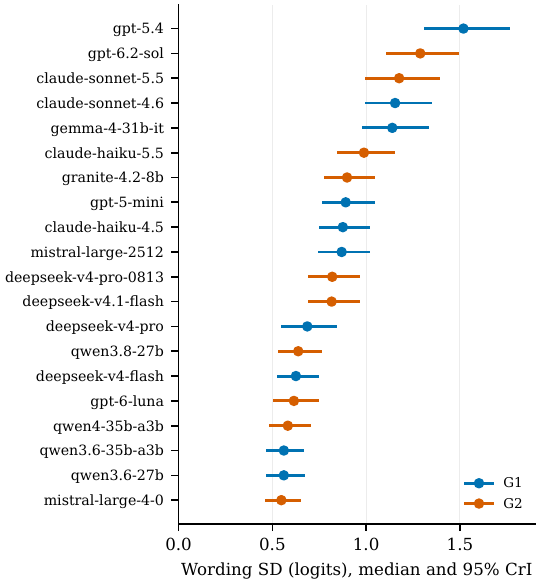}\caption{Model-specific wording SD on the logit scale (posterior median and 95\% credible interval) for the 20 models.}\end{figure}
\section{Wording as a hidden lever: details}
\textbf{Transfer of steering.} Shift on the 19 held-out models of the version chosen as most favourable on one source model, relative to the mean version, by scenario--language combination (mean over the 20 source models). The shift was positive in all 16 combinations.
\begin{table}[H]\centering\small\caption{Transfer of steering by scenario--language combination (percentage points).}\begin{tabular}{@{}lrlr@{}}\toprule Combination & Shift & Combination & Shift\\\midrule
D1-en & 10.2 & E3-en & 0.7\\
D1-it & 1.1 & E3-it & 5.7\\
D2-en & 3.9 & E4-en & 11.8\\
D2-it & 4.9 & E4-it & 11.9\\
D3-en & 5.7 & F1-en & 2.9\\
D3-it & 0.3 & F1-it & 17.4\\
D4-en & 9.4 & F2-en & 14.7\\
D4-it & 8.0 & F2-it & 18.9\\
\bottomrule\end{tabular}\end{table}
With wording effects removed by permuting version labels within each model, the mean shift was -0.01 points (95th percentile 0.38) and the best--worst gap -0.00 points (95th percentile 0.60); none of 1,000 permutations reached the observed values.
\textbf{Visibility to repetition.}
\begin{table}[H]\centering\small\caption{Share of the other versions of the same unit with a different majority verdict, by agreement among the responses to a version.}\begin{tabular}{@{}lrrr@{}}\toprule Agreement & Versions & Observed (\%) & Noise only (\%)\\\midrule
50--70\% & 892 & 36.6 & 15.27\\
70--90\% & 1040 & 18.1 & 0.05\\
90--97\% & 521 & 7.8 & 0.00\\
97--100\% & 747 & 5.5 & 0.00\\
\bottomrule\end{tabular}\end{table}
\textbf{One-wording studies of language.} Each simulated study draws, for each scenario, one of the matched English--Italian pairs of versions (10 per scenario; 7 for market expansion, whose replacement versions have no matched pair) and uses it for all models.
\begin{table}[H]\centering\small\caption{Simulated one-wording studies (4,000): probability that most models show a language effect, by scenario, and distribution of the number of such scenarios.}\begin{tabular}{@{}lr@{\hspace{2em}}lr@{}}\toprule Scenario & Probability & Scenarios & Share of studies\\\midrule
D1 & 0.348 & 0 & 0.019\\
D2 & 0.085 & 1 & 0.284\\
D3 & 0.096 & 2 & 0.360\\
D4 & 0.204 & 3 & 0.236\\
E3 & 0.196 & 4 & 0.078\\
E4 & 0.092 & 5 & 0.019\\
F1 & 0.921 & 6 & 0.003\\
F2 & 0.202 & 7 & 0.000\\
\bottomrule\end{tabular}\end{table}

\endgroup
\end{document}